\documentclass[10pt,twocolumn,letterpaper]{article}

\usepackage[pagenumbers]{cvpr} 

\definecolor{customblue}{rgb}{0.21,0.49,0.74}

\usepackage{xspace}
\newcommand{\method}{\mbox{{AVS}}\xspace} 

\usepackage{makecell}
\usepackage[table]{xcolor}
\definecolor{Gray}{gray}{0.9}
\usepackage{dsfont}
\usepackage{multirow}
\usepackage{pifont}
\newcommand{\vsas}{VSAS\xspace}
\newcommand{\pifive}{$\pi_{0.5}$\xspace}
\newcommand{\groot}{GR00T\xspace}

\usepackage{adjustbox}

\definecolor{failbg}{RGB}{252,236,232}
\newcolumntype{F}{>{\columncolor{failbg}}c}
\newcommand{\lightmidrule}{\arrayrulecolor{black!25}\midrule\arrayrulecolor{black}}
\newcommand{\lv}[1]{\hspace{0.8em}#1}

\newcommand{\nvar}[1]{{\scriptsize\textcolor{black!55}{(#1)}}}
\newcommand{\sr}[1]{{\scriptsize\textcolor{black!55}{(SR #1\%)}}}

\newcommand{\std}[1]{{\scriptsize$\,\pm\,$#1}}

\definecolor{venuecolor}{RGB}{2,132,199}   
\newcommand{\venue}[1]{{\scriptsize\textcolor{venuecolor}{#1}}}

\usepackage{algorithm}
\usepackage{algpseudocode}
\algrenewcommand\algorithmicrequire{\textbf{Input:}}
\algrenewcommand\algorithmicensure{\textbf{Output:}}

\definecolor{cvprblue}{rgb}{0.21,0.49,0.74}
\usepackage[pagebackref,breaklinks,colorlinks,allcolors=cvprblue]{hyperref}

\def\confName{CVPR}
\def\confYear{2027}

\title{Visual State-Attention Stagnation for Detecting and Escaping VLA Failures}

\author{Hyeonbeom Choi \quad Daechul Ahn \quad Taewook Kang \quad Jonghyun Choi\thanks{%
JC is with ECE, IPAI and ASRI at Seoul National University.
Correspondence to: Jonghyun Choi \textless{}jonghyunchoi@snu.ac.kr\textgreater{}.} \\
Seoul National University \\
{\tt\small \{gusqja1228,daechulahn,tw.kang,jonghyunchoi\}@snu.ac.kr}
}

\begin{document}
\setcounter{footnote}{1}
\maketitle



\begin{abstract}
Vision-Language-Action (VLA) models may enable general-purpose robotic manipulation, yet current state of the arts are often trapped in loops of ineffective actions, repeating similar actions from nearly unchanged observations until the execution budget runs out, leading to task failure.
Existing approaches to detect or recover from failures typically rely on auxiliary models, labeled failure data, or repeated policy forward passes, limiting their practicality at deployment.
In such loops, we instead look inside the policy and observe that its visual state and action-related visual attention jointly change little across decisions, a phenomenon we coin \emph{Visual State-Attention Stagnation (\vsas)}.
Building on this, we propose a training-free failure detector that accumulates a per-decision \vsas score over time and raises a failure alarm when \vsas persists.
To break these loops, we further propose \method (Amplified Visual State), a training-free method that amplifies the small differences in the visual state, gated by the stagnation score, aiming to make the outcome of the policy's attempts stand out and shift its attention and, with it, its action.
Experiments with four VLA policies show that our detector outperforms existing failure detectors, including training-based ones, and that \method improves task success in in-distribution and out-of-distribution settings and on a real robot, rivaling training-based mitigation methods, both with a single forward pass per decision.
\end{abstract}


\section{Introduction}
\label{sec:intro}

\begin{figure}[t!]
    \centering
    \includegraphics[width=0.92\linewidth]{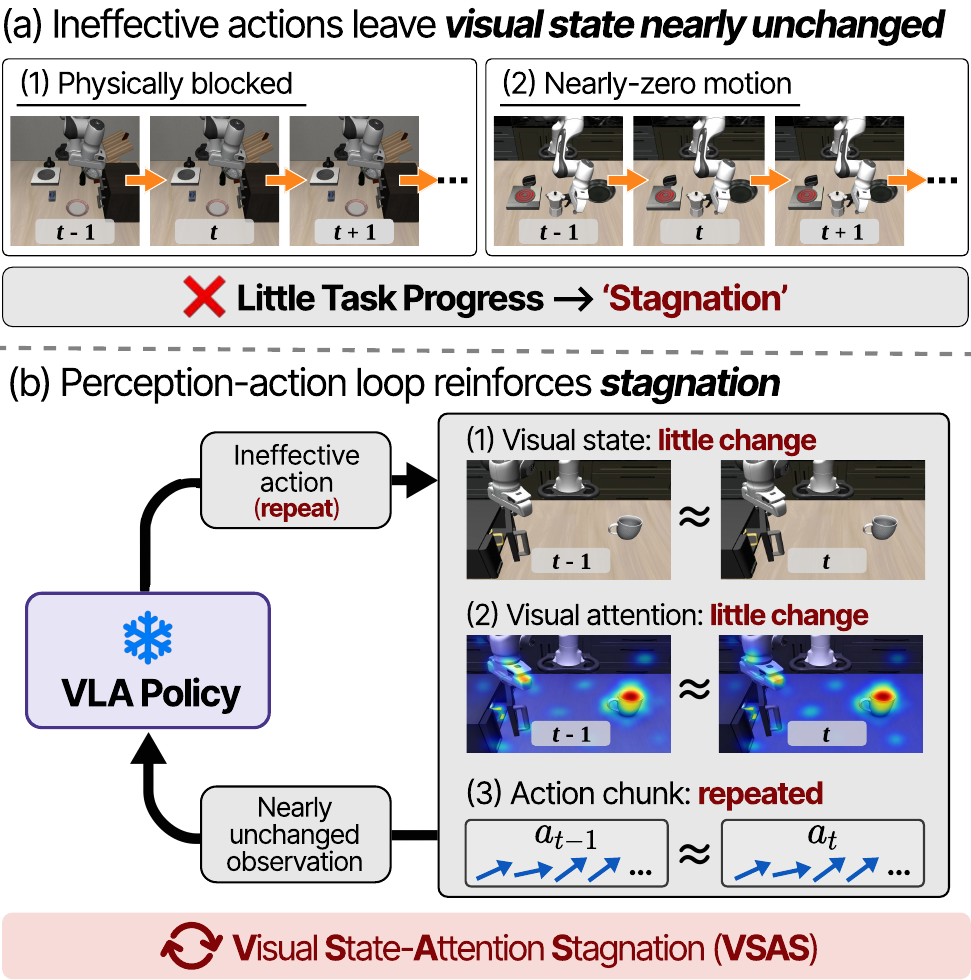}
    \caption{\textbf{Visual state--attention stagnation (VSAS) in VLA models.}
    (a) Ineffective actions, whether physically blocked or with nearly zero motion, leave the visual state nearly unchanged and make little task progress.
    (b) Under the nearly unchanged observation, the visual state and the visual attention change little, and the policy repeats its action chunk, which again leaves the scene unchanged. This perception--action loop reinforces the stagnation, and its persistence, termed VSAS, signals a higher risk of failure.}
    \label{fig:teaser}
    \vspace{-0.5em}
\end{figure}

Vision-Language-Action (VLA) models generate actions from visual observations and language instructions, offering a path toward general-purpose embodied agents~\cite{kim2024openvla,intelligence2025pi05,bjorck2025gr00t}.
During execution, however, VLAs often generate ineffective actions that leave the environment nearly unchanged, either because the commanded motion is physically blocked~\cite{zhu2026wmpo} or because the policy produces near-zero motion despite an unfinished task~\cite{ma2026failurespot} (\cref{fig:teaser}a).
Under such ineffective actions, the VLA may continue generating similar actions from nearly unchanged observations, becoming trapped in a repetitive loop that can exhaust a limited execution budget without making task progress, ultimately leading to task failure~\cite{ma2026failurespot,gu2025safe}.
This raises a question: \emph{why do VLAs persist in ineffective actions, and how can we steer them toward actions that advance the task?}

Existing approaches to detect or recover from failures typically rely on auxiliary models, labeled failure data, or repeated policy forward passes~\cite{agia2024unpacking,gu2025safe,romer2025failure,zhao2026flare}, which limits their practicality at deployment.
Instead, to understand why such ineffective actions persist, we look inside the VLA policy and consider the \emph{perception-action loop} through which it interacts with its environment.
Within this loop, visual observations guide action generation, while the resulting actions affect the environment and shape subsequent observations~\cite{bajcsy1988active,bajcsy2018revisiting}.
Specifically, the vision encoder's representation of the observed scene (hereafter, the \emph{visual state}) captures what the VLA policy sees, while action-related visual attention modulates how visual features contribute to action generation~\cite{zhang2026focusvla,xiao2025avavla}.
But, when actions fail to change the scene, subsequent visual states remain nearly unchanged.
Since most VLAs rely only on the current observation and instruction, without considering previous attempts, these recurring visual states may lead to similar action-related attention patterns and action predictions as before.
Consequently, the policy continues generating ineffective actions without making progress (\cref{fig:teaser}b).
We refer to this joint stagnation of visual states and action-related attention as \emph{\textbf{V}isual \textbf{S}tate-\textbf{A}ttention \textbf{S}tagnation} (\textbf{\vsas}).

While brief \vsas can occur during successful execution, persistent \vsas may indicate that the policy remains trapped in an unproductive perception-action loop, repeatedly acting without making task progress~\cite{agia2024unpacking}. 
Under a limited execution budget, such prolonged stagnation can prevent task completion, making persistent \vsas a potential diagnostic signal for task failure during execution.
Motivated by this insight, we propose a \vsas-based failure detector that computes a stagnation score at each decision and accumulates evidence of its persistence to identify task failures during VLA execution.
In particular, since both signals underlying \vsas are readily available during policy inference, our detector requires neither labeled failure data, auxiliary models, nor additional policy forward passes.

Then, \emph{how can we break this stagnation loop?}
Even during \vsas, the visual state still differs slightly from its recent history, reflecting what the policy attempts, such as a slight motion of the arm or of the object it pushes.
These small differences, however, are overshadowed by the more salient content of the scene, so the policy fails to perceive the outcome of its own attempts, keeps attending to the same visual evidence as at previous decisions, and repeats its previous action (see the qualitative example in \cref{sec:exp-quali}).
Video action recognition faces a similar problem, as the subtle motion between frames, which often carries the key cue to an action, can be overshadowed by the more salient content the frames share~\cite{li2018resound,choi2019why}, and prior work addresses it by amplifying temporal differences between adjacent frames to make this motion salient~\cite{li2020tea,wang2021tdn,wu2012eulerian,oh2018learning}.

Inspired by this, we propose \textbf{\method} (\textbf{A}mplified \textbf{V}isual \textbf{S}tate), a training-free steering method that amplifies these small differences in the visual state at inference time.
By making the subtle outcome of the policy's attempts stand out, we aim to guide the policy's attention toward this outcome and help the policy mitigate \vsas.
We hypothesize that the attention, once shifted to this outcome, changes the action, so that the policy no longer repeats its previous one (\cref{fig:mtx}).
In addition, as amplification during normal execution could disturb a policy making progress, \method gates it by our detector's stagnation score, so that it acts mainly in persistent loops and fades once attention shifts.


We evaluate both methods on four VLA policies spanning flow-matching and autoregressive action generation~\cite{intelligence2025pi05,bjorck2025gr00t,shukor2025smolvla,pertsch2025fast}, under in-distribution (ID) and out-of-distribution (OOD) settings~\cite{liu2023libero,fei2025liberoplus,nasiriany2026robocasa365} and on a real robot.
Our detector outperforms existing detectors, including resampling- and training-based ones, with a wider margin on the more failure-prone benchmark~\cite{nasiriany2026robocasa365}.
\method consistently improves task success in both ID and OOD settings and on a real robot, matching or exceeding training-based mitigation methods.
These results show that the policy's own visual state-attention dynamics can serve both failure detection and recovery, without auxiliary models, labeled failure data, or additional forward passes.


\begin{figure*}[t!]
    \centering
    \includegraphics[width=1\linewidth]{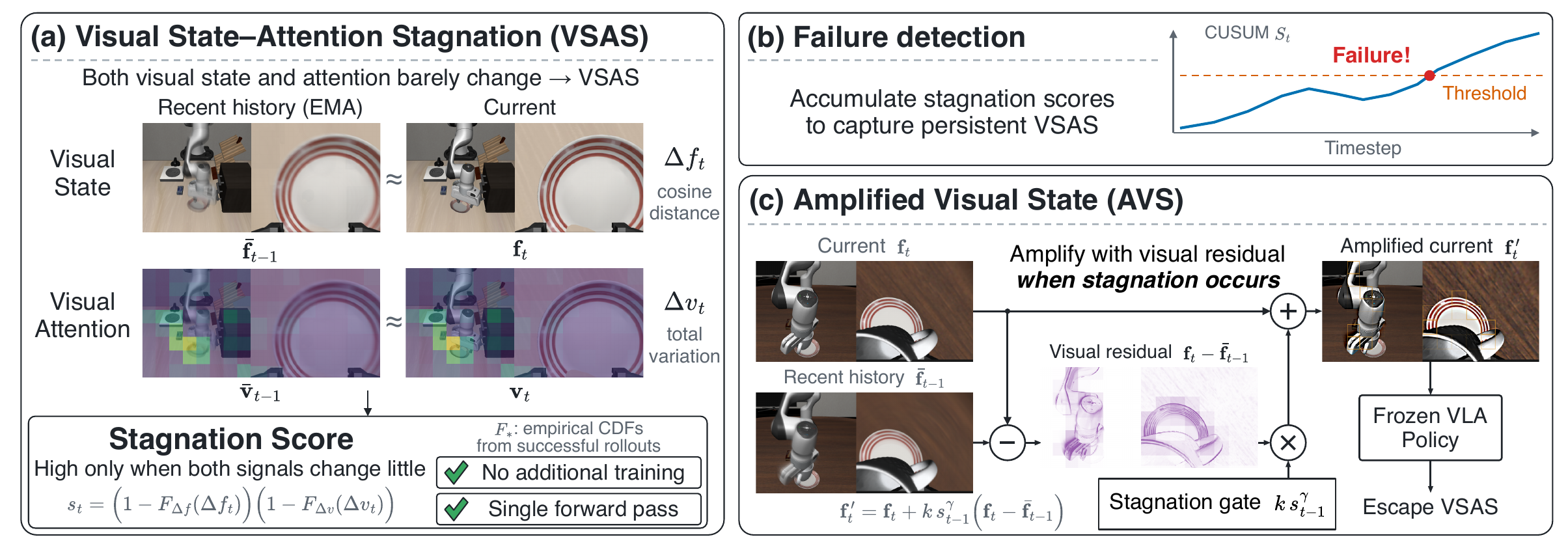}
    \caption{\textbf{Overview of \vsas-based failure detection and steering with \method.}
    (a) At each decision, we measure the changes of the visual state ($\Delta f_t$) and the action-related visual attention ($\Delta v_t$) from their recent history, and combine the two into a stagnation score $s_t$ that is high only when both are small.
    (b) We accumulate $s_t$ over decisions and raise a failure alarm once persistent \vsas drives the sum above a calibrated threshold.
    (c) \method amplifies the residual between the current visual state and its recent history, gated by the preceding stagnation score, to help the frozen policy escape \vsas.
    Both require no additional training and run within a single forward pass.}
    \label{fig:overview}
    \vspace{-0.5em}
\end{figure*}

\section{Related Work}
\label{sec:related}

\vspace{0.5em}
\noindent\textbf{Failure detection for VLAs.}
Existing failure monitors primarily rely on policy outputs, including disagreement across action chunks or samples~\cite{agia2024unpacking,huang2026actprobe,zheng2026rewindil,seligmann2026vlafail}, denoising loss~\cite{lee2025diffdagger}, action uncertainty and novelty~\cite{romer2025failure}, and flow-field geometry~\cite{rao2026geometry,romer2026uncertainty}.
Other approaches train failure monitors using policy features, trajectory statistics, or distribution-shift information~\cite{gu2025safe,park2026hideandseek,zhu2026vlascope}.
Progress- and state-based monitors use vision-language models~\cite{agia2024unpacking,zhao2026flare}, 3D geometry~\cite{xiao2026care}, learned stage and risk estimation~\cite{song2026vlacorrector}, or physical-state verification~\cite{zhao2026commitflow}.
In contrast, our detector monitors the joint stagnation of visual states and action-related attention, providing a failure signal without labeled failure data, auxiliary models, or additional policy forward passes.

\vspace{0.5em}
\noindent\textbf{Failure recovery for VLAs.}
Recovery methods combine failure detection with corrective behaviors.
Several approaches use auxiliary models like VLMs to monitor execution and guide recovery~\cite{lin2025failsafe,zhao2026flare,song2026vlacorrector,zhao2026commitflow}.
State-level methods restore previous states or select intermediate milestones~\cite{lou2026safeloop,zheng2026rewindil,shin2026b2ff}, while behavior-level methods execute learned corrective primitives~\cite{xiao2026care}, distill behavioral intent~\cite{lee2026indi}, or use successful and failed trajectories to improve action generation~\cite{zhang2026traceflow,zhao2026carf,yu2026failpatch}.
Unlike these approaches, our method steers the frozen policy through its visual representations using stagnation-aware feedback, with no additional training or recovery models and within a single pass.



\section{VSAS as a Failure Signal}
\label{sec:vsas_failure_det}

During execution, a VLA policy can become trapped in a repetitive perception-action loop when its actions leave the observed scene nearly unchanged, either because the commanded motion is physically blocked~\cite{zhu2026wmpo} or because the policy produces near-zero motion~\cite{ma2026failurespot}.
Such loops exhaust the execution budget without task progress and can end in task failure~\cite{agia2024unpacking,ma2026failurespot,gu2025safe}.
Here, we characterize and quantify this loop inside the policy as \vsas, the joint stagnation of visual states and action-related attention (\cref{sec:vsas}), and detect failures by monitoring the persistence of \vsas across decisions (\cref{sec:vsas_detector}), as shown in~\cref{fig:overview}.

\subsection{Visual State-Attention Stagnation (\vsas)}
\label{sec:vsas}

Within the perception-action loop, the vision encoder represents each observation as a \emph{visual state}, and action-related visual attention modulates how this evidence contributes to the predicted actions~\cite{xiao2025avavla,zhang2026focusvla}.
When actions barely change the scene, the visual state stays nearly constant across decisions, and the action-related attention often does too.
We refer to this joint stagnation of visual states and attention as \emph{Visual State-Attention Stagnation} (\vsas), under which the policy keeps predicting similar actions.

\vspace{0.5em}
\noindent\textbf{Visual state and action-related attention.}
At each decision step $t$, that is, each policy call whose predicted action chunk is then executed, the vision encoder of a VLA policy turns the observations into a visual state, and the action tokens attend to its tokens to predict the chunk~\cite{zhao2023learning,intelligence2025pi05,bjorck2025gr00t}.
To measure \vsas during task execution, we take one signal from each of these two steps, namely the visual state $\mathbf{f}_t$, which records what the policy sees, and the \emph{action-related visual attention} $\mathbf{v}_t$, which records where the policy looks when predicting the action.
Specifically, the visual state $\mathbf{f}_t\in\mathbb{R}^{N\times D}$ is the output of the vision encoder~\cite{dosovitskiy2021image,zhai2023sigmoid}, the $N$ tokens of dimension $D$ that it passes to the multimodal backbone.
For $\mathbf{v}_t$, let $\mathbf{A}^{\ell,h,q}_t$ denote the attention weights of action token $q$ at head $h$ of layer $\ell$.
We average them over heads, predicted action tokens, and the layers $\mathcal{L}$ in which action tokens attend to visual-state tokens.
Since action tokens also attend to non-visual tokens such as language, we keep only the weights on the $N$ visual-state tokens and renormalize them into a distribution $\mathbf{v}_t\in\Delta^{N-1}$,
\begin{equation}
    \mathbf{v}_t \;\propto\;
    \frac{1}{|\mathcal{L}|}\sum_{\ell\in\mathcal{L}}
    \operatorname*{mean}_{h,\,q}
    \mathbf{A}^{\ell,h,q}_t\Big|_{\text{visual-state tokens}}.
    \label{eq:v}
\end{equation}
For flow-matching policies, we read the attention at the final denoising step.
Since these action tokens are denoised from noise sampled at every decision, $\mathbf{v}_t$ can change even when $\mathbf{f}_t$ does not.
We rely only on how $\mathbf{v}_t$ changes across decisions, which we measure next, and do not treat it as a faithful attribution of individual decisions~\cite{jain2019attention,abnar2020quantifying}.

\vspace{0.5em}
\noindent\textbf{Measuring temporal changes.}
Since \vsas is a stagnation that unfolds over decisions, we track how much each signal changes across decisions.
Comparing a signal only with the previous decision, however, would mistake a brief pause for stagnation, even when the policy is making progress.
We therefore compare each signal with its recent history, summarized by exponential moving averages (EMAs), which require only constant memory and set the length of this history with a single parameter $\alpha$, about $1/(1-\alpha)$ decisions,
\begin{equation}
    \begin{aligned}
        \bar{\mathbf{f}}_t &= \alpha\bar{\mathbf{f}}_{t-1}+(1-\alpha)\mathbf{f}_t, \\
        \bar{\mathbf{v}}_t &= \alpha\bar{\mathbf{v}}_{t-1}+(1-\alpha)\mathbf{v}_t,
    \end{aligned}
    \label{eq:ewma}
\end{equation}
with $\bar{\mathbf{f}}_0=\mathbf{f}_0$, $\bar{\mathbf{v}}_0=\mathbf{v}_0$ and $\alpha=0.9$ unless stated otherwise, and measure the changes for $t\ge1$ as
\begin{align}
    \Delta f_t &= \frac{1}{N}\sum_{i=1}^{N}
    \Big(1-\cos\big(\mathbf{f}_t[i],\bar{\mathbf{f}}_{t-1}[i]\big)\Big),
    \label{eq:df} \\
    \Delta v_t &= \frac{1}{2}\big\lVert\mathbf{v}_t-\bar{\mathbf{v}}_{t-1}\big\rVert_1,
    \label{eq:dv}
\end{align}
where $\Delta f_t$ is the mean per-token cosine distance and $\Delta v_t$ the total-variation distance, each to the preceding EMA (see \cref{sec:suppl-dist} for a comparison with alternative distances).
Because the EMA retains earlier variation, the two changes stay high through a brief pause and fall only when the stillness persists.

\begin{figure}[t!]
    \centering
    \includegraphics[width=0.98\linewidth]{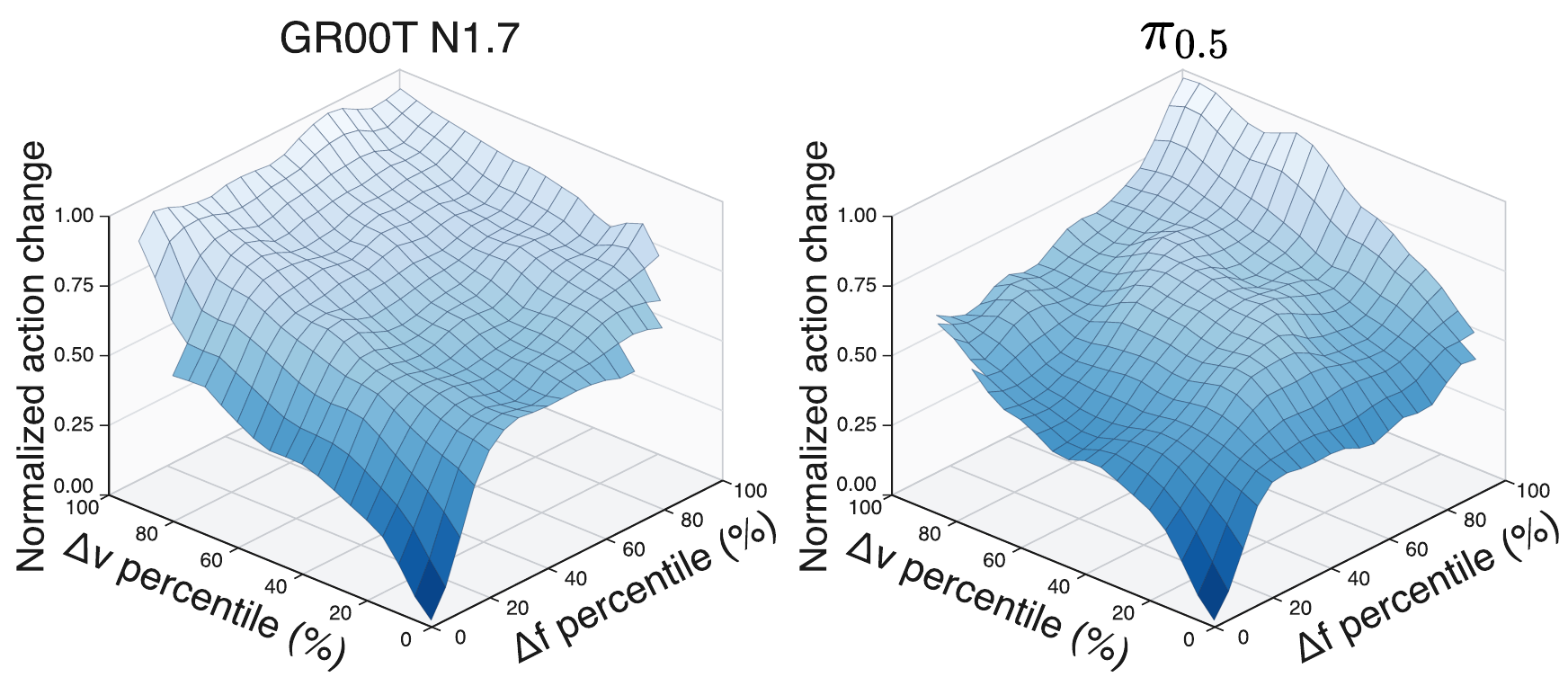}
    \caption{\textbf{Normalized action change versus visual-state and attention changes.} Action change, the difference between the executed action chunks of consecutive decisions, on LIBERO-ID for \groot N1.7 (left) and \pifive (right), averaged within percentile bins of $\Delta f_t$ and $\Delta v_t$, smoothed, and min--max normalized per policy. It drops sharply only in the corner where both changes are small, so the action repeats only when both signals stagnate.}
    \label{fig:mtx}
    \vspace{-0.5em}
\end{figure}

\vspace{0.5em}
\noindent\textbf{Action change follows both signals.}
With the two changes defined, we verify that the policy keeps predicting similar actions under \vsas.
For every decision of the LIBERO-ID rollouts of \groot N1.7 and \pifive, we measure the \emph{action change}, the difference between the executed action chunks of this decision and the previous one, and average it over decisions in the same percentile bin of $\Delta f_t$ and $\Delta v_t$ (shown min-max normalized per policy in \cref{fig:mtx}; details in \cref{sec:suppl-mtx}).
For both policies, the action change drops sharply only in the corner where both $\Delta f_t$ and $\Delta v_t$ are small, and rises as either one increases, even along the edges where the other stays small.
In particular, along the edge where the visual state barely changes, the action still changes once the attention moves, so the attention carries information that the visual state alone does not.
Since the action thus repeats only when both signals stagnate together, we argue that a measure of \vsas should be high only when both changes are small.

\vspace{0.5em}
\noindent\textbf{Quantifying \vsas.}
We therefore quantify \vsas at each decision with a stagnation score that combines the visual-state change $\Delta f_t$ and the attention change $\Delta v_t$ and is high only when both are small.
Since the two changes have different scales, we first map each through its empirical cumulative distribution function, $F_{\Delta f}$ or $F_{\Delta v}$, estimated on successful calibration rollouts, which places both on a common percentile scale without distributional assumptions~\cite{li2020copod,li2023ecod}.
We then define the stagnation score as
\begin{equation}
    s_t =
    \big(1-F_{\Delta f}(\Delta f_t)\big)
    \big(1-F_{\Delta v}(\Delta v_t)\big).
    \label{eq:s}
\end{equation}
Each factor represents the fraction of successful decisions that change more than the current one, following ECDF-based scoring~\cite{li2023ecod}.
This algebraic product~\cite{zadeh1965fuzzy} acts as a soft AND, so $s_t$ is high only when both changes are small.

\subsection{\vsas-Based Failure Detection}
\label{sec:vsas_detector}

The stagnation score describes a single decision, and a high score alone is weak evidence of failure, since successful executions can also stall for a few decisions.
Failure instead shows up as \vsas that persists across decisions, so we detect it by accumulating the stagnation score over time.

\vspace{0.5em}
\noindent\textbf{Accumulating stagnation evidence.}
Following a prior runtime monitor~\cite{rao2026geometry}, we use a one-sided cumulative sum (CUSUM)~\cite{page1954cusum},
\begin{equation}
    S_t = \max\!\Big(0,\;S_{t-1}+\frac{s_t-\mu}{\sigma}-c\Big),
    \label{eq:cusum}
\end{equation}
where $\mu$ and $\sigma$ are the mean and standard deviation of $s_t$ on successful calibration rollouts and $c$ is a slack ($c=0.25$ throughout).
$S_t$ grows only while $s_t$ exceeds $\mu+c\sigma$ and shrinks otherwise, so evidence from short stalls in successful episodes fades instead of building up.

\vspace{0.5em}
\noindent\textbf{Alarm threshold and calibration.}
An alarm is raised when $S_t$ first exceeds a threshold $\eta$, set by conformal calibration~\cite{angelopoulos2023conformal} on the peak statistic $\max_t S_t$ of $M$ successful calibration rollouts.
We take $\eta$ as the $\lceil (M+1)(1-\delta)\rceil$-th smallest peak, which targets a false-alarm rate of $\delta$ on successful executions ($M=50$ and $\delta=0.1$).
Since all calibration quantities ($F_{\Delta f}$, $F_{\Delta v}$, $\mu$, $\sigma$, and $\eta$) are estimated from successful in-distribution rollouts, the detector needs no failure examples.
Because both signals underlying \vsas are read from policy inference, it also needs no robot state, no auxiliary model, and no additional policy forward pass.


\section{Escaping \vsas via Visual Amplification}
\label{sec:mitigate}

Once in \vsas, the policy derives similar attention and actions from a nearly unchanged visual state (\cref{sec:vsas}) and can stay in this loop until the budget runs out.
The visual state still differs slightly from its recent history, reflecting the outcome of the policy's attempts, but this difference is overshadowed by the more salient content of the scene, leaving the attention unchanged.
We thus posit that breaking the loop requires making this difference stand out, so that the policy perceives the outcome of its attempts and shifts its attention and, with it, its action.
To this end, we propose \method, which amplifies this difference (\cref{sec:vs-amp}), measured against the visual state's recent history (\cref{sec:ema-residual}), with a gain growing with stagnation (\cref{sec:gating}).

\begin{table*}[t!]
    \centering
    \caption{\textbf{Failure detection on LIBERO-ID.} AUROC (\%), true-positive rate (TPR, \%) at a 10\% false-alarm level and timestep-wise accuracy (TWA, \%)~\cite{romer2025failure}, with higher values indicating better performance. Following prior work~\cite{rao2026geometry}, all methods are evaluated using the same CUSUM-based failure detection protocol. SR denotes the success rate of the original policy; the hyphen (-) indicates methods not applicable to autoregressive $\pi_0$-FAST. Best results are in \textbf{bold} and second best are \underline{underlined}.}
    \label{tab:detect_libero}
    \footnotesize
    \setlength{\tabcolsep}{3pt}
    \renewcommand{\arraystretch}{1.1}
    \begin{adjustbox}{width=\textwidth}
    \begin{tabular}{lcccccccccccc}
        \toprule
        & \multicolumn{3}{c}{\pifive~\sr{96.7}} & \multicolumn{3}{c}{\groot N1.7~\sr{94.5}} & \multicolumn{3}{c}{$\pi_0$-FAST~\sr{90.6}} & \multicolumn{3}{c}{SmolVLA~\sr{80.6}} \\
        \cmidrule(lr){2-4} \cmidrule(lr){5-7} \cmidrule(lr){8-10} \cmidrule(lr){11-13}
        Method & AUROC$\uparrow$ & TPR$\uparrow$ & TWA$\uparrow$ & AUROC$\uparrow$ & TPR$\uparrow$ & TWA$\uparrow$ & AUROC$\uparrow$ & TPR$\uparrow$ & TWA$\uparrow$ & AUROC$\uparrow$ & TPR$\uparrow$ & TWA$\uparrow$ \\
        \midrule
        \multicolumn{13}{l}{\textit{Single-forward \& training-free methods}} \\
        \lv{TIDE~\venue{(RA-L'26)}} & 89.1 & 71.6 & 64.3 & \underline{96.5} & \underline{88.1} & \underline{68.2} & 86.5 & 67.4 & 63.3 & 97.6 & 94.6 & \textbf{76.0} \\
        \lv{Accel~\venue{(arXiv'26)}} & 89.0 & 70.6 & 61.5 & 93.5 & 80.6 & 63.1 & - & - & - & 95.6 & 89.9 & 69.7 \\
        \rowcolor{Gray}
        \lv{\vsas (\textbf{Ours})} & \textbf{99.4} & \textbf{99.5} & \textbf{73.5} & \textbf{98.8} & \textbf{99.1} & \textbf{68.9} & \textbf{99.2} & \textbf{98.4} & \textbf{70.9} & \textbf{99.1} & \textbf{98.4} & 71.4 \\
        \lightmidrule
        \multicolumn{13}{l}{\textit{Multiple-forward methods}} \\
        \lv{STAC~\venue{(CoRL'24)}} & 90.2 & 69.7 & \underline{65.9} & 91.5 & 73.9 & 60.1 & 93.8 & 82.3 & \underline{68.6} & \underline{98.8} & \underline{97.9} & \underline{74.9} \\
        \lv{Diff-DAgger~\venue{(ICRA'25)}} & 86.9 & 67.7 & 62.3 & 91.3 & 72.5 & 61.6 & - & - & - & 82.0 & 61.2 & 59.6 \\
        \lv{ACE~\venue{(NeurIPS'25)}} & 90.8 & 74.0 & 62.9 & 85.4 & 56.3 & 55.7 & 79.6 & 64.6 & 62.1 & 91.9 & 83.2 & 62.8 \\
        \lightmidrule
        \multicolumn{13}{l}{\textit{Training-based methods}} \\
        \lv{SAFE-MLP~\venue{(NeurIPS'25)}} & 92.4 & 79.4 & 63.0 & 95.0 & 83.3 & 62.8 & \underline{96.4} & \underline{89.5} & 67.8 & 95.6 & 89.2 & 67.2 \\
        \lv{SAFE-LSTM~\venue{(NeurIPS'25)}} & \underline{93.3} & \underline{80.7} & 63.6 & 93.9 & 78.6 & 61.8 & 93.2 & 81.5 & 66.1 & 97.0 & 92.7 & 69.5 \\
        \bottomrule
    \end{tabular}
    \end{adjustbox}
    \vspace{-0.5em}
\end{table*}

\begin{table}[t!]
    \centering
    \caption{\textbf{Failure detection on RoboCasa365} (Atomic-Seen). \vsas{} uses $\alpha = 0.95$. Metrics and protocol as in \cref{tab:detect_libero}; three rollout seeds pooled (2,700 episodes per policy); SR: success rate of the policy on these episodes. Best in \textbf{bold}, second best \underline{underlined}.}
    \label{tab:detect_rc}
    \footnotesize
    \setlength{\tabcolsep}{2.5pt}
    \renewcommand{\arraystretch}{1.1}
    \begin{adjustbox}{max width=\linewidth}
    \begin{tabular}{lcccccc}
        \toprule
        & \multicolumn{3}{c}{\pifive~\sr{43.1}} & \multicolumn{3}{c}{\groot N1.5~\sr{47.0}} \\
        \cmidrule(lr){2-4} \cmidrule(lr){5-7}
        Method & AUROC & TPR & TWA & AUROC & TPR & TWA \\
        \midrule
        \multicolumn{7}{l}{\textit{Single-forward \& training-free methods}} \\
        \lv{TIDE~\venue{(RA-L'26)}} & 72.9 & 31.4 & \underline{54.2} & 73.6 & 38.9 & \underline{55.7} \\
        \lv{Accel~\venue{(arXiv'26)}} & 62.5 & 18.8 & 48.9 & 70.6 & 35.3 & 54.9 \\
        \rowcolor{Gray}
        \lv{\vsas (\textbf{Ours})} & \textbf{95.5} & \textbf{85.0} & \textbf{60.5} & \textbf{87.4} & \textbf{61.6} & \textbf{56.4} \\
        \lightmidrule
        \multicolumn{7}{l}{\textit{Multiple-forward methods}} \\
        \lv{STAC~\venue{(CoRL'24)}} & 49.1 & 24.6 & 50.4 & 49.2 & 9.8 & 47.4 \\
        \lv{Diff-DAgger~\venue{(ICRA'25)}} & 56.0 & 16.9 & 48.4 & 39.2 & 11.9 & 47.4 \\
        \lv{ACE~\venue{(NeurIPS'25)}} & 62.8 & 36.1 & 53.9 & 68.4 & 26.9 & 50.2 \\
        \lightmidrule
        \multicolumn{7}{l}{\textit{Training-based methods}} \\
        \lv{SAFE-MLP~\venue{(NeurIPS'25)}} & \underline{77.6} & \underline{48.4} & 53.1 & \underline{77.0} & \underline{45.3} & 53.2 \\
        \lv{SAFE-LSTM~\venue{(NeurIPS'25)}} & 72.4 & 34.1 & 51.4 & 70.0 & 34.8 & 50.8 \\
        \bottomrule
    \end{tabular}
    \end{adjustbox}
    \vspace{-0.5em}
\end{table}

\subsection{Amplified Visual State (\method)}
\label{sec:vs-amp}

Even during \vsas, the visual state differs slightly from the states preceding it.
These small differences reflect what the policy attempts, such as a slight motion of the arm or of the object it pushes, but they can be overshadowed by the more salient content of the scene.
The policy then fails to perceive the outcome of its own attempts and keeps attending to the same visual evidence as at previous decisions, so it predicts the same action again and remains trapped in \vsas (\cref{sec:exp-quali}).
Video action recognition~\cite{carreira2017quo,feichtenhofer2019slowfast} faces a similar problem, as the subtle motion between frames, which often carries the key cue to an action, can be overshadowed by the more salient content the frames share~\cite{simonyan2014two,li2018resound,choi2019why}.
To address this, prior work amplifies temporal changes between adjacent frames to make this subtle motion salient~\cite{lee2018motion,jiang2019stm,li2020tea,wang2021tdn,wu2012eulerian,oh2018learning}.

Inspired by this, we amplify the small differences in the visual state (\method), hypothesizing that the outcome of the policy's attempts then stands out against the more salient content of the scene and draws the attention toward it.
The shifted attention would in turn change the visual evidence that drives the action, allowing the policy to predict a different action and escape \vsas.
In its simplest form, we amplify the difference from the previous decision, $\mathbf{d}_t=\mathbf{f}_t-\mathbf{f}_{t-1}$, and pass the result to the rest of the frozen policy, as in activation steering~\cite{li2023inference,turner2023activation},
\begin{equation}
    \mathbf{f}'_t = \mathbf{f}_t + \lambda_t\,\mathbf{d}_t,
    \label{eq:amp}
\end{equation}
where $\lambda_t\ge0$ is the amplification gain.
We refine this form by measuring the difference against the recent history of the visual state rather than its previous value (\cref{sec:ema-residual}) and by setting $\lambda_t$ from the degree of stagnation (\cref{sec:gating}).

\subsection{Visual Change Against Recent History}
\label{sec:ema-residual}

Momentary \vsas may not be a risk in itself, as successful executions can also stall for a few decisions, whereas persistent \vsas traps the policy and can lead to failure (\cref{sec:vsas_detector}).
To help the policy perceive these small differences in such persistent stagnation, we compare the visual state not with that of the previous decision but with its \emph{recent history}, summarized by the EMA of \cref{eq:ewma} as in measuring \vsas (\cref{sec:vsas}), and amplify the residual $\mathbf{r}_t=\mathbf{f}_t-\bar{\mathbf{f}}_{t-1}$ instead of $\mathbf{d}_t$.
The EMA captures the state that has persisted over recent decisions, so the residual measures how the current visual state departs from it, as in running-average background subtraction in video, which compares each frame with an exponential moving average of past frames~\cite{wren1997pfinder,piccardi2004background}.
The two differences are related by
\begin{equation}
    \mathbf{r}_t
    = \mathbf{d}_t+\alpha\mathbf{r}_{t-1}
    = \sum_{j=0}^{t-1}\alpha^j\mathbf{d}_{t-j}
    \label{eq:resid}
\end{equation}
for $t\geq1$, with $\mathbf{r}_0=\mathbf{0}$.
The residual is thus an exponentially weighted sum of recent consecutive differences, which keeps the latest one at full weight and reduces to $\mathbf{d}_t$ for $\alpha=0$.
Because the EMA retains earlier variation over about $1/(1-\alpha)$ decisions, ten for $\alpha=0.9$, the residual is not reset by a momentary pause.
Since this EMA is already maintained for \vsas, \method introduces no additional state.

\subsection{Stagnation-Gated Amplification}
\label{sec:gating}

Persistent \vsas calls for timely intervention.
Intervening during normal execution, however, could disturb a policy that is making progress, since unconditional steering alters behavior even where no intervention is needed~\cite{lee2025programming}.
We therefore let the amplification grow with stagnation, scaling the gain by the stagnation score of the previous decision~\cite{choi2026scale}, $\lambda_t=k\,s_{t-1}^{\gamma}$, which gives, for $t\ge2$,
\begin{equation}
    \mathbf{f}'_t = \mathbf{f}_t + k\,s_{t-1}^{\gamma}\,\mathbf{r}_t,
    \label{eq:fmod}
\end{equation}
where the hyperparameters $k$ and $\gamma$ set the amplification magnitude and how sharply the gain concentrates on stagnation, respectively.
With $s_{t-1}\in[0,1]$, the gain acts as a soft gate~\cite{hochreiter1997long} bounded by $k$, staying weak when either signal changes substantially and strengthening as stagnation persists.
Using $s_{t-1}$ rather than $s_t$ keeps \method online without an additional forward pass, since $s_t$ depends on the attention computed in the current forward pass.
The gate also turns itself off once the amplification takes effect.
Since the attention $\mathbf{v}_t$ is read from the forward pass that uses the amplified state $\mathbf{f}'_t$, an attention shift caused by the amplification raises $\Delta v_t$, which lowers $s_t$ and thus the gain at the next decision.


\begin{table}[t!]
    \centering
    \caption{\textbf{Steering with \method on LIBERO-ID.} Success rate (\%) per suite and on average, over three seeds. \textsuperscript{\dag}Requires additional training, with results taken from~\cite{zheng2026afil,zhang2026traceflow}; \method is training-free.}
    \label{tab:mitigate}
    \footnotesize
    \setlength{\tabcolsep}{4pt}
    \renewcommand{\arraystretch}{1.1}
    \begin{adjustbox}{width=0.92\linewidth}
    \begin{tabular}{lccccc}
        \toprule
        Policy & Spatial~$\uparrow$ & Object~$\uparrow$ & Goal~$\uparrow$ & Long~$\uparrow$ & Avg. \\
        \midrule
        \pifive & 98.2 & 98.5 & 97.5 & 92.6 & 96.7 \\
        \lv{+ AFIL$^\dagger$} & \textbf{99.8} & \textbf{99.7} & 98.1 & 95.8 & \textbf{98.4} \\
        \lv{+ TraceFlow$^\dagger$} & - & - & - & - & 98.0 \\
        \rowcolor{Gray}
        \lv{+ \method (\textbf{Ours})} & 99.3 & 98.9 & \textbf{99.1} & \textbf{96.1} & \textbf{98.4} \\
        \lightmidrule
        \groot N1.7 & 96.1 & 97.5 & 96.4 & 87.9 & 94.5 \\
        \rowcolor{Gray}
        \lv{+ \method (\textbf{Ours})} & \textbf{98.0} & \textbf{98.5} & \textbf{97.7} & \textbf{92.3} & \textbf{96.6} \\
        \lightmidrule
        $\pi_0$-FAST & 96.3 & 97.8 & 93.1 & 75.3 & 90.6 \\
        \rowcolor{Gray}
        \lv{+ \method (\textbf{Ours})} & \textbf{97.6} & \textbf{99.0} & \textbf{93.7} & \textbf{79.3} & \textbf{92.4} \\
        \lightmidrule
        SmolVLA & 85.7 & 86.3 & 83.6 & 66.9 & 80.6 \\
        \rowcolor{Gray}
        \lv{+ \method (\textbf{Ours})} & \textbf{86.3} & \textbf{87.5} & \textbf{84.3} & \textbf{70.1} & \textbf{82.1} \\
        \bottomrule
    \end{tabular}
    \end{adjustbox}
    \vspace{-0.5em}
\end{table}

\section{Experiments}

\subsection{Experimental Setups}
\label{sec:exp}

\vspace{0.5em}
\noindent\textbf{VLA policies and baselines.}
We evaluate four VLA policies~\cite{intelligence2025pi05,bjorck2025gr00t,shukor2025smolvla,pertsch2025fast} on LIBERO~\cite{liu2023libero}, covering flow-matching and autoregressive action generation, and use the \pifive and \groot N1.5 on RoboCasa365~\cite{nasiriany2026robocasa365}.
For failure detection, we compare with three groups of monitoring baselines.
\emph{Multiple-forward methods}~\cite{agia2024unpacking,lee2025diffdagger,romer2025failure} run multiple forward passes at every decision and derive a failure score from them.
\emph{Training-based methods}~\cite{gu2025safe} learn a failure predictor from labeled rollouts.
\emph{Single-forward \& training-free methods}~\cite{zheng2026rewindil,rao2026geometry}, like ours, require neither extra samples nor training.
For steering, we compare with the training-based AFIL~\cite{zheng2026afil} and TraceFlow~\cite{zhang2026traceflow} on \pifive, using their reported results.
Baseline details are in \cref{sec:suppl-baselines}.

\vspace{0.5em}
\noindent\textbf{Benchmarks.}
For ID, we use LIBERO~\cite{liu2023libero} (hereafter LIBERO-ID), and for OOD, LIBERO-Plus~\cite{fei2025liberoplus}, which perturbs the LIBERO tasks at graded levels.
For failure detection, we additionally use the Atomic-Seen split of RoboCasa365~\cite{nasiriany2026robocasa365}.
Benchmark details are in \cref{sec:suppl-bench}.

\begin{table}[t!]
    \centering
    \caption{\textbf{Steering with \method on a real robot.} Success rate (\%) of \groot N1.7 per task and on average, over 24 trials per task.}
    \label{tab:real}
    \footnotesize
    \setlength{\tabcolsep}{3pt}
    \renewcommand{\arraystretch}{1.1}
    \begin{adjustbox}{width=\linewidth}
    \begin{tabular}{lccccc}
        \toprule
        Policy & PnPLemon & PlaceFruits & StackCube & HangTape & Avg. \\
        \midrule
        \groot N1.7 & 79.2 & 16.7 & 41.7 & 58.3 & 49.0 \\
        \rowcolor{Gray}
        \lv{+ \method (\textbf{Ours})} & \textbf{95.8} & \textbf{33.3} & \textbf{66.7} & \textbf{66.7} & \textbf{65.6} \\
        \bottomrule
    \end{tabular}
    \end{adjustbox}
    \vspace{-0.5em}
\end{table}

\vspace{0.5em}
\noindent\textbf{Evaluation protocol.}
For failure detection, we pool three rollout seeds per policy, giving 6,000 episodes on LIBERO-ID and 2,700 on RoboCasa365.
Following prior work~\cite{rao2026geometry}, all monitors share the same CUSUM-based episode-level scoring.
We mainly report AUROC, the true-positive rate (TPR) at a nominal 10\% false-alarm rate, and the timestep-wise accuracy (TWA)~\cite{romer2025failure}, which also rewards early alarms.
For steering, we use task success rate (SR, \%) as the primary metric, since escaping stagnation does not necessarily imply task recovery, and compare policies with and without \method.
On a real UR10e robot, we fine-tune \groot N1.7 on four tabletop tasks and evaluate each task over 24 trials with and without \method from matched initial configurations, calibrating $F_{\Delta f}$ and $F_{\Delta v}$ on successful rollouts without \method.
Further details of the evaluation protocol and results on additional detection metrics are in \cref{sec:suppl-eval}.

\vspace{0.5em}
\noindent\textbf{Implementation details.}
We estimate all calibration statistics and the alarm threshold from 50 successful in-distribution rollouts and keep them fixed under distribution shift.
\Cref{sec:suppl-settings} gives the policy-specific settings, including the per-policy hyperparameters ($\alpha$, $k$, and $\gamma$) in \cref{tab:suppl-avs} and the real-robot setup in \cref{sec:suppl-real}.


\subsection{Quantitative Results}
\label{sec:exp-results}
We quantitatively evaluate the failure-detection performance of \vsas and examine the effect of steering with \method in ID and OOD settings and on a real robot.

\vspace{0.5em}
\noindent\textbf{Detecting failures with \vsas.}
\Cref{tab:detect_libero,tab:detect_rc} compare our detector with existing failure detectors across VLA policies and benchmarks.
On LIBERO-ID, we outperform all baselines in AUROC and TPR on all four policies, with AUROCs of at least 98.8\%.
On the more failure-prone RoboCasa365, the margin widens, with AUROCs 17.9 and 10.4 percentage points (pp) above the strongest baseline, SAFE-MLP, for \pifive and \groot N1.5.
In terms of TWA, which also rewards early alarms, we achieve the best result in five of the six policy-benchmark settings, the exception being SmolVLA, where TIDE and STAC raise alarms earlier.
Notably, whereas the strongest baselines rely on repeated action sampling or failure-labeled training data, we achieve these results without auxiliary models, failure data, or additional forward passes, demonstrating that \vsas, read from the policy itself, is a strong and inexpensive failure signal.

\begin{table}[t!]
    \centering
    \caption{\textbf{\vsas under graded perturbations.} Success rate (SR, \%) and stagnation fraction $\phi$ (\%) over all, successful ($\phi_{\mathrm{succ}}$), and failed ($\phi_{\mathrm{fail}}$) episodes, per perturbation family and level (level 0 is unperturbed). All calibration is fixed from LIBERO-ID.}
    \label{tab:shift}
    \footnotesize
    \setlength{\tabcolsep}{3pt}
    \renewcommand{\arraystretch}{1.1}
    \begin{adjustbox}{width=0.88\linewidth}
    \begin{tabular}{ccccc@{\hspace{12pt}}cccc}
        \toprule
        & \multicolumn{4}{c}{\pifive} & \multicolumn{4}{c}{\groot N1.7} \\
        \cmidrule(lr){2-5} \cmidrule(lr){6-9}
        Level & SR & $\phi$ & $\phi_{\mathrm{succ}}$ & $\phi_{\mathrm{fail}}$ & SR & $\phi$ & $\phi_{\mathrm{succ}}$ & $\phi_{\mathrm{fail}}$ \\
        \midrule
        0 & 96.7 & 23.0 & 21.7 & 64.2 & 94.5 & 22.0 & 19.4 & 65.9 \\
        \lightmidrule
        \multicolumn{9}{l}{\textit{Camera viewpoint}} \\
        1 & 94.6 & 25.0 & 22.5 & 67.8 & 88.3 & 27.1 & 21.4 & 70.0 \\
        2 & 90.2 & 30.3 & 26.1 & 68.5 & 70.1 & 39.6 & 24.0 & 76.3 \\
        3 & 80.1 & 38.6 & 30.6 & 70.9 & 52.8 & 49.6 & 25.2 & 76.9 \\
        \lightmidrule
        \multicolumn{9}{l}{\textit{Robot initial state}} \\
        1 & 95.3 & 28.1 & 26.1 & 68.5 & 90.5 & 23.5 & 18.7 & 68.7 \\
        2 & 81.2 & 39.0 & 31.2 & 72.3 & 58.7 & 43.4 & 23.5 & 71.6 \\
        3 & 64.8 & 49.7 & 35.1 & 76.6 & 35.7 & 57.1 & 26.8 & 73.8 \\
        \lightmidrule
        \multicolumn{9}{l}{\textit{Sensor noise}} \\
        1 & 92.7 & 50.3 & 47.7 & 83.9 & 84.1 & 29.5 & 21.6 & 71.2 \\
        2 & 69.8 & 75.1 & 68.8 & 89.7 & 65.5 & 44.9 & 27.8 & 77.6 \\
        3 & 58.4 & 82.3 & 75.9 & 91.3 & 59.5 & 53.6 & 35.9 & 79.7 \\
        \bottomrule
    \end{tabular}
    \end{adjustbox}
    \vspace{-0.5em}
\end{table}

\vspace{0.5em}
\noindent\textbf{Steering with \method.}
In the ID setting (\cref{tab:mitigate}), steering with \method improves the success rates of all four policies by 1.5 to 2.1 percentage points (pp), with the largest gains on the Long suite.
On \pifive, it even matches AFIL~\cite{zheng2026afil} and exceeds TraceFlow~\cite{zhang2026traceflow}, both requiring additional training, and outperforms AFIL on the harder Goal and Long suites.
In the OOD setting, it improves the average success rates of \pifive and \groot N1.7 by 2.0 and 1.4 pp, with gains in all seven perturbation families for both policies (see \cref{sec:suppl-ood} and \cref{tab:mitigate-ood} for per-family results).
On the real robot (\cref{tab:real}), it improves the average success rate of \groot N1.7 by 16.6 pp, with gains on all four tasks.
These results show that \method steers policies toward task completion across VLA architectures, under distribution shift, and on a real robot, without additional training or forward passes.

\begin{table}[t!]
    \centering
    \caption{\textbf{Component ablation on LIBERO-ID.} \emph{VSS only} and \emph{VAS only} replace the stagnation score with its visual-state term $1-F_{\Delta f}$ or attention term $1-F_{\Delta v}$ alone, \emph{\vsas\ w/o EMA} compares each signal with the previous decision instead of its EMA ($\alpha=0$), and \emph{Constant} fixes the score to $s_t=1$ so that \method amplifies at every decision, which applies to steering only (-). Failure detection follows \cref{tab:detect_libero}, with TPR@5\% at a 5\% false-alarm rate. Steering reports the SR (\%) with \method, with the change from the base policy (success rate next to its name) in parentheses. Best in \textbf{bold}.}
    \label{tab:ablation}
    \small
    \setlength{\tabcolsep}{3pt}
    \renewcommand{\arraystretch}{1.1}
    \begin{adjustbox}{max width=\linewidth}
    \begin{tabular}{lcccc}
        \toprule
        & \multicolumn{3}{c}{Failure detection} & Steering \\
        \cmidrule(lr){2-4} \cmidrule(lr){5-5}
        Variant & AUROC$\uparrow$ & TPR@10\%$\uparrow$ & TPR@5\%$\uparrow$ & SR$\uparrow$ \\
        \midrule
        \multicolumn{5}{l}{\textit{\pifive}~\sr{96.7}} \\
        \lv{VSS only} & 99.2 & 98.0 & 95.0 & 96.5\,{\scriptsize\textcolor{black!55}{($-$0.2)}} \\
        \lv{VAS only} & \textbf{99.4} & 99.4 & 97.2 & 97.8\,{\scriptsize\textcolor{black!55}{(+1.1)}} \\
        \arrayrulecolor{black!25}\cmidrule(lr){1-5}\arrayrulecolor{black}
        \lv{\vsas\ w/o EMA} & 95.9 & 89.7 & 84.8 & 97.2\,{\scriptsize\textcolor{black!55}{(+0.5)}} \\
        \lv{Constant ($s_t=1$)} & - & - & - & 84.9\,{\scriptsize\textcolor{black!55}{($-$11.8)}} \\
        \addlinespace[2pt]
        \rowcolor{Gray}
        \lv{\vsas\ (\textbf{full})} & \textbf{99.4} & \textbf{99.5} & \textbf{97.9} & \textbf{98.4}\,{\scriptsize\textcolor{black!55}{(+1.7)}} \\
        \lightmidrule
        \multicolumn{5}{l}{\textit{\groot N1.7}~\sr{94.5}} \\
        \lv{VSS only} & 98.3 & 96.6 & 88.5 & 95.5\,{\scriptsize\textcolor{black!55}{(+1.0)}} \\
        \lv{VAS only} & 98.0 & 95.3 & 86.2 & 96.2\,{\scriptsize\textcolor{black!55}{(+1.7)}} \\
        \arrayrulecolor{black!25}\cmidrule(lr){1-5}\arrayrulecolor{black}
        \lv{\vsas\ w/o EMA} & 96.8 & 91.1 & 79.7 & 95.9\,{\scriptsize\textcolor{black!55}{(+1.4)}} \\
        \lv{Constant ($s_t=1$)} & - & - & - & 93.5\,{\scriptsize\textcolor{black!55}{($-$1.0)}} \\
        \addlinespace[2pt]
        \rowcolor{Gray}
        \lv{\vsas\ (\textbf{full})} & \textbf{98.8} & \textbf{99.1} & \textbf{91.8} & \textbf{96.6}\,{\scriptsize\textcolor{black!55}{(+2.1)}} \\
        \bottomrule
    \end{tabular}
    \end{adjustbox}
    \vspace{-0.5em}
\end{table}

\subsection{In-depth Analyses}
\label{sec:exp-analysis}
Since runtime monitors are calibrated in distribution but deployed under shift~\cite{agia2024unpacking,romer2025failure}, we first examine whether \vsas, calibrated on LIBERO-ID, still separates failed from successful episodes under graded perturbations.
We then ablate each component, namely the two terms of the stagnation score, the EMA reference, and the stagnation gate, to test whether each is needed for detection and steering.
We use \pifive and \groot N1.7 for both analyses.

\vspace{0.5em}
\noindent\textbf{\vsas under distribution shift.}
We apply three graded perturbation families of LIBERO-Plus (camera viewpoint, robot initial state, and sensor noise), keeping all calibration from LIBERO-ID, and measure the stagnation fraction $\phi$, the fraction of an episode's decisions with $s_t \geq \tau$, where $\tau$ is the 75th percentile of $s_t$ on successful LIBERO-ID rollouts (\cref{tab:shift}; details in \cref{sec:suppl-graded}).
For all three families and both policies, $\phi$ rises and the success rate falls monotonically with the perturbation level.
At every level, failed episodes stagnate more than successful ones, so \vsas still separates the two under shift.
The separation narrows, however, under sensor noise, where $\phi$ of successful episodes also rises sharply.
\vsas thus remains a failure signal under distribution shift, although strong sensor noise also raises it in episodes that eventually succeed.

\vspace{0.5em}
\noindent\textbf{Component ablation of \vsas.}
\Cref{tab:ablation} evaluates each component in both roles of the score, detecting failures and gating \method, and reports TPR at a stricter 5\% false-alarm rate, since TPR@10\% is near saturation.
Although the visual-state and attention changes are correlated (see \cref{sec:suppl-corr}), neither the visual-state stagnation term (VSS) nor the visual-attention stagnation term (VAS) alone matches the full score consistently.
For detection, VSS only and VAS only reach an AUROC of at least 98.0\%, but the stronger one varies by policy, and the full score is best or tied-best on every metric, most clearly in TPR@5\%, where \groot N1.7 rises from 88.5\% with the better term to 91.8\%.
For steering, VSS only helps little ($-0.2$ and $+1.0$ pp), likely because it also opens the gate when the visual state is still but attention moves (\cref{fig:mtx}), whereas the full score helps most ($+1.7$ and $+2.1$ pp).

\vspace{0.5em}
\noindent\textbf{EMA reference and stagnation gate.}
To test whether comparing each signal with its recent history matters, \vsas\ w/o EMA compares it only with the previous decision.
This lowers TPR@5\% by 13.1 and 12.1 pp for \pifive and \groot N1.7, likely because brief pauses in successful rollouts then look like stagnation and raise the calibrated threshold (\cref{sec:vsas}), and also reduces the steering gain to $+0.5$ and $+1.4$ pp.
To test whether amplification should be restricted to stagnation, we fix the score to $s_t=1$, so that \method amplifies at every decision.
This lowers the success rate below that of the base policy, by 11.8 and 1.0 pp, indicating that amplification during normal execution disturbs a policy that is making progress (\cref{sec:gating}).
Gating by the stagnation score thus turns this harm into a consistent gain.


\begin{figure}[t!]
    \centering
    \includegraphics[width=\linewidth]{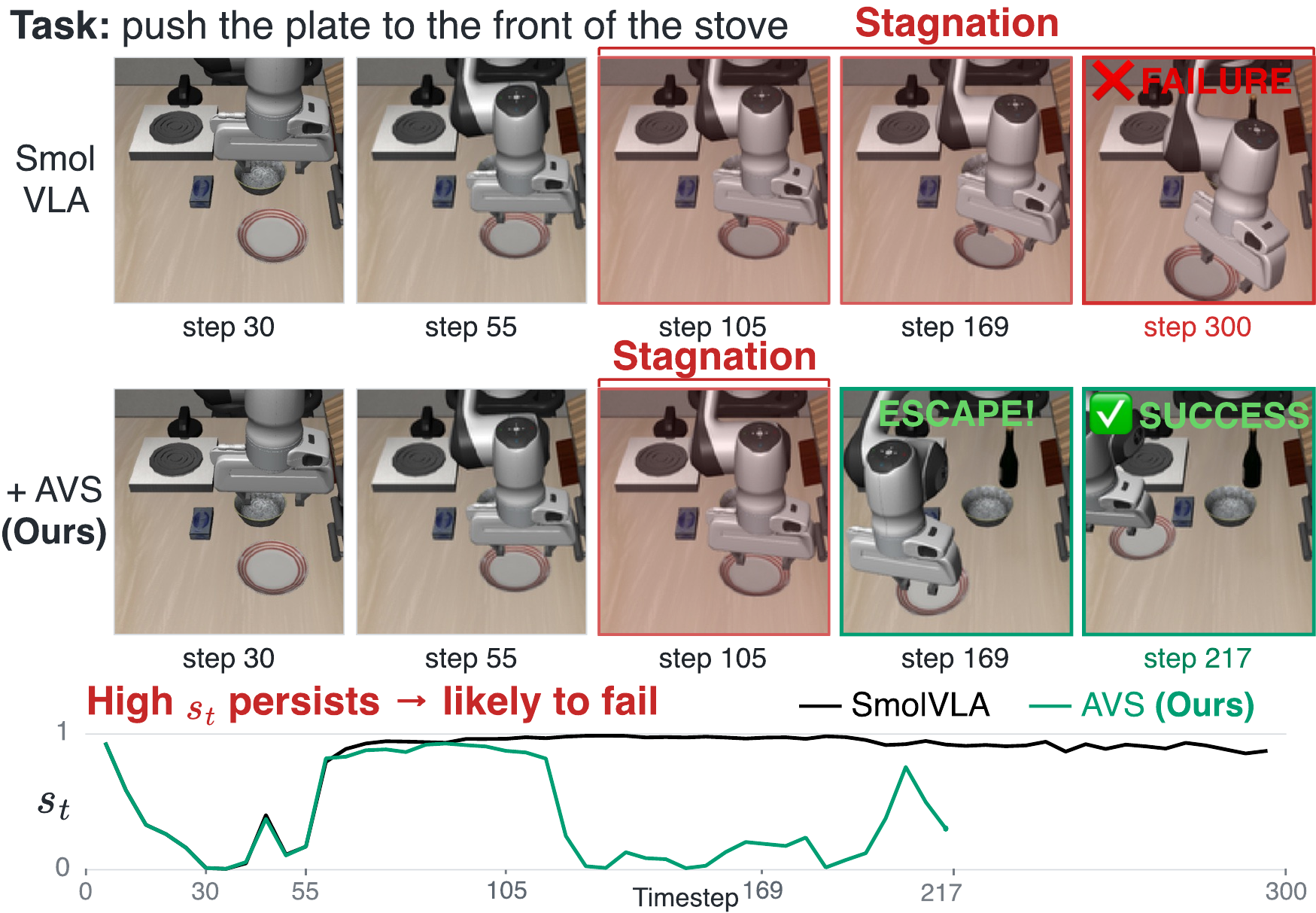}
    \caption{\textbf{Qualitative analysis of VSAS monitoring and recovery with AVS.} SmolVLA on a LIBERO-Goal task without (top) and with \method (middle), and their stagnation scores $s_t$ (bottom). Without \method, $s_t$ stays high and the rollout fails; \method, amplifying visual state by the preceding $s_t$, escapes stagnation and succeeds.}
    \label{fig:quali}
    \vspace{-0.5em}
\end{figure}

\begin{figure}[t!]
    \centering
    \includegraphics[width=\linewidth]{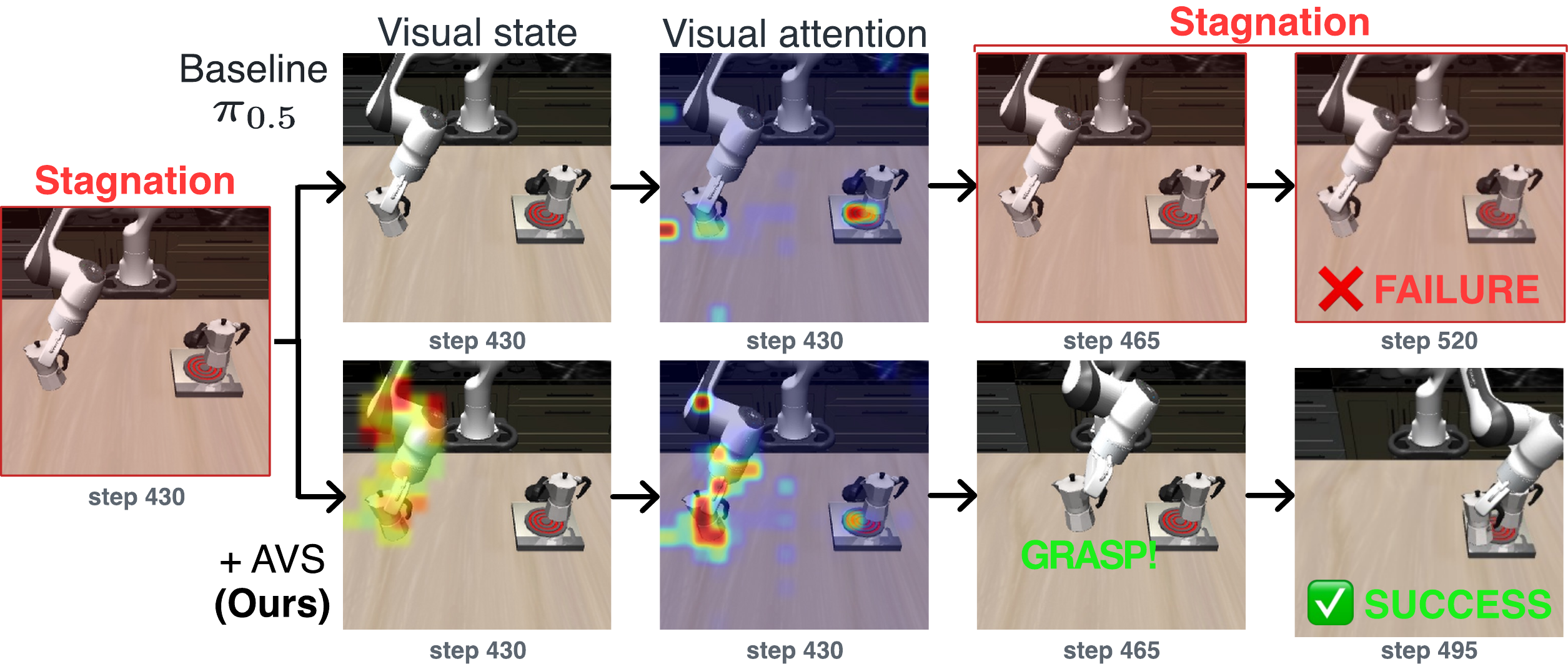}
    \caption{\textbf{Qualitative analysis of the attention shift induced by \method.} \pifive on a LIBERO-Long task without (top) and with \method (bottom). 
    At step 430, \method amplifies the visual-state change, with highly amplified regions highlighted, and the visual attention shifts to the gripper and the pot, where the subtle motion occurs.
    By step 465, the baseline remains stagnant, while \method escapes.}
    \label{fig:avs_mech}
    \vspace{-0.5em}
\end{figure}

\subsection{Qualitative Results}
\label{sec:exp-quali}
To illustrate how \vsas provides a warning signal for potential failure and guides steering with \method, \cref{fig:quali} compares SmolVLA rollouts with and without \method on the same LIBERO-Goal task.
In both rollouts, the stagnation score $s_t$ rises sharply around step 55.
Without \method, the policy continues generating ineffective actions while $s_t$ remains high, ultimately failing at the step limit (step 300).
In contrast, \method uses the preceding stagnation score to adaptively amplify visual-state differences, so the policy escapes stagnation and completes the task.
\cref{fig:avs_mech} further shows how \method affects the action-related attention of \pifive.
At step 430, both rollouts observe a similar stagnant scene.
In the visual-state column, the highlight marks the tokens that \method amplifies, with warmer colors for stronger amplification; it concentrates on the arm and the moka pot at the gripper, making their subtle motion salient.
In the visual-attention column, warmer colors mark the tokens that receive more action-related attention, which shifts from the stove in the baseline to the gripper and the pot with \method.
By step 465, the baseline remains in the same pose and eventually fails, whereas the policy with \method grasps the pot and succeeds.
This example shows qualitatively that amplifying the visual-state change redirects the attention of the policy and lets it escape \vsas.
\Cref{sec:suppl-qual} gives visualization details and additional qualitative results.




\section{Conclusion}
\label{sec:conclusion}
We identify Visual State-Attention Stagnation (\vsas), the joint stagnation of the visual state and action-related attention that keeps a VLA policy repeating ineffective actions.
Reading \vsas from signals computed during inference, we build a training-free failure detector that outperforms existing detectors, including training-based ones, and still separates failed from successful episodes under graded distribution shift.
To break the loop, we further propose \method, which amplifies the small differences in the visual state, gated by the stagnation score, and improves task success across four VLA policies, under distribution shift, and on a real robot, without training or additional forward passes.

\section{LLM Usage Statement}
We used ChatGPT and Claude only in an assistive capacity, \ie, to edit or refine content produced by the authors.
For writing, we used these tools to improve the grammar, phrasing, and readability of author-written drafts of the main text and supplementary material, and to obtain reviewer-style feedback on the full manuscript; the authors assessed this feedback and decided which revisions to make.
For code and experiments, we used them to refine and debug author-written code for implementation, experiment execution, and result analysis, while the experimental design and interpretation of results were determined by the authors.
For figures, we used them to refine author-produced figures and visualizations (\eg, adjusting plotting scripts and layouts).
No LLMs or generative AI tools were used for research ideas, hypotheses, claims, or conclusions; related work and citations; or data generation, dataset creation, or annotation.
All AI-assisted outputs were reviewed, verified, and revised by the authors, who take full responsibility for all content.


{
    \small
    \bibliographystyle{ieeenat_fullname}
    \bibliography{main}
}

\clearpage
\maketitlesupplementary

\small

\section{Alternative Distances and Stagnation Signals}
\label{sec:suppl-signals}

This section examines two design choices behind the stagnation score of Sec.~\ref{sec:vsas}.
\Cref{sec:suppl-dist} tests whether failure detection depends on the particular distances of Eqs.~(\ref{eq:df}) and~(\ref{eq:dv}), and \cref{sec:suppl-simple} tests whether the policy's internal signals are needed at all, by replacing them with simple stagnation signals read from the raw images or the robot state.
The choice of distance barely changes detection, whereas \vsas{} outperforms every simple signal in both failure detection and steering.

\subsection{Alternative Distance Measures}
\label{sec:suppl-dist}
This subsection compares the distances of Eqs.~(\ref{eq:df}) and~(\ref{eq:dv}) with alternatives, as referred to in Sec.~\ref{sec:vsas}.
For $\Delta f_t$, the cosine distance between each token and its EMA reference is replaced with the $L_2$ or the $L_1$ norm of their difference, averaged over the tokens as in Eq.~(\ref{eq:df}).
For $\Delta v_t$, the total variation is replaced with the $L_2$ distance, the Kullback--Leibler divergence of the current attention from its EMA reference, or the Jensen--Shannon divergence.
All variants are computed on the episodes of Tab.~\ref{tab:detect_libero} and follow its protocol (\cref{tab:suppl-dist}).
The detection performance is insensitive to the distance: every alternative stays within 0.1 points of AUROC of the default for \pifive{} and within 0.7 points for \groot{} N1.7.
The TPR of \pifive{} changes by at most 0.2 points, and for \groot{} N1.7 the default distances give the highest TPR, with the $L_2$ distance of $\Delta v_t$ the lowest (96.5\% against 99.1\%).

\subsection{Comparison with Simple Stagnation Signals}
\label{sec:suppl-simple}
A natural question is whether \vsas{} reduces to detecting that the robot or the scene has stopped changing.
\Cref{tab:suppl-simple} compares it with three simple stagnation signals that read the raw images or the robot state instead of the policy's internal signals.
\emph{Pixel change} is the mean absolute difference, over both camera images, between the current image and the EMA of the preceding images, divided by 255.
\emph{End-effector displacement} is the Euclidean distance between the current end-effector position and the EMA of the preceding positions.
\emph{Joint velocity} is the Euclidean norm of the velocities of the seven arm joints at the decision.
Each signal $x_t$ is turned into a stagnation score $1 - F_x(x_t)$ with its empirical CDF on successful rollouts, as each factor of Eq.~(\ref{eq:s}), and replaces $s_t$ in both of its roles.
For failure detection, the score is accumulated by the CUSUM of Eq.~(\ref{eq:cusum}) under the protocol of Tab.~\ref{tab:detect_libero}, with the EMA coefficient $\alpha = 0.9$.
For steering, the score of the previous decision gates \method{} in place of $s_{t-1}$ in Eq.~(\ref{eq:fmod}), while the amplified residual and the settings ($k = 1$, $\gamma = 1$, and the $\alpha$ of \cref{tab:suppl-avs}) are unchanged.
Failure detection uses the episodes of Tab.~\ref{tab:detect_libero}, which pool three rollout seeds (6,000 episodes per policy), and the success rate of each simple gate is averaged over three rollout seeds (2,000 episodes per seed), with the base policy and the \vsas{} gate taken from Tab.~\ref{tab:mitigate}.

For failure detection, \vsas{} has the highest AUROC and TPR on both policies.
The end-effector displacement comes closest on \pifive{} (98.5\% AUROC and 94.6\% TPR against 99.4\% and 99.5\%), and the pixel change is the weakest, with a TPR of 67.8\% and 55.0\%.
For steering, no simple signal reaches the success rate of the \vsas{} gate (98.4\% and 96.6\%).
The effect of a simple gate also depends on the policy: the pixel-change gate helps \groot{} N1.7 (95.9\% against 94.5\% without steering) but leaves \pifive{} at the success rate of the base policy (96.7\%), and the end-effector gate lowers the success rate of \pifive{} to 93.9\%, below that of the base policy.

\begin{table}[t!]
    \centering
    \caption{\textbf{Alternative distances.} AUROC / TPR at a 10\% false-alarm rate (\%) of \vsas{} on LIBERO-ID when the distance of $\Delta f_t$ or of $\Delta v_t$ is replaced and the other is kept at its default; protocol of Tab.~\ref{tab:detect_libero}, three seeds pooled. Gray: the distances of Eqs.~(\ref{eq:df}) and~(\ref{eq:dv}).}
    \label{tab:suppl-dist}
    \footnotesize
    \setlength{\tabcolsep}{5pt}
    \begin{adjustbox}{max width=\linewidth}
    \begin{tabular}{lcc}
        \toprule
        Distance & \pifive{} & \groot{} N1.7 \\
        \midrule
        \multicolumn{3}{l}{\textit{Visual-state change $\Delta f_t$ (with total variation for $\Delta v_t$)}} \\
        \rowcolor{Gray}
        \lv{Cosine (\textbf{Ours})} & 99.4 / 99.5 & 98.8 / 99.1 \\
        \lv{$L_2$} & 99.4 / 99.7 & 98.7 / 98.3 \\
        \lv{$L_1$} & 99.4 / 99.6 & 98.7 / 98.5 \\
        \lightmidrule
        \multicolumn{3}{l}{\textit{Attention change $\Delta v_t$ (with cosine for $\Delta f_t$)}} \\
        \rowcolor{Gray}
        \lv{Total variation (\textbf{Ours})} & 99.4 / 99.5 & 98.8 / 99.1 \\
        \lv{$L_2$} & 99.3 / 99.4 & 98.1 / 96.5 \\
        \lv{Kullback--Leibler} & 99.4 / 99.6 & 98.6 / 98.2 \\
        \lv{Jensen--Shannon} & 99.4 / 99.6 & 98.6 / 98.2 \\
        \bottomrule
    \end{tabular}
    \end{adjustbox}
\end{table}

\begin{table}[t!]
    \centering
    \caption{\textbf{Comparison with simple stagnation signals.} Each signal replaces the stagnation score for failure detection (AUROC / TPR at a 10\% false-alarm rate, \%; protocol of Tab.~\ref{tab:detect_libero}) and as the gate of \method{} (success rate, SR, \%; the amplification of Eq.~(\ref{eq:fmod}) is unchanged). LIBERO-ID; detection pools three rollout seeds (6,000 episodes per policy) and the SR of the simple gates is the mean over three rollout seeds (2,000 episodes per seed and policy), with the rows without steering and with \vsas{} from Tab.~\ref{tab:mitigate}. Best in bold.}
    \label{tab:suppl-simple}
    \footnotesize
    \setlength{\tabcolsep}{4pt}
    \begin{adjustbox}{max width=\linewidth}
    \begin{tabular}{lcccc}
        \toprule
        & \multicolumn{2}{c}{\pifive{}} & \multicolumn{2}{c}{\groot{} N1.7} \\
        \cmidrule(lr){2-3} \cmidrule(lr){4-5}
        Stagnation signal & AUROC / TPR & SR & AUROC / TPR & SR \\
        \midrule
        No steering & -- & 96.7 & -- & 94.5 \\
        \lightmidrule
        Pixel change & 90.1 / 67.8 & 96.7 & 87.5 / 55.0 & 95.9 \\
        End-effector displacement & 98.5 / 94.6 & 93.9 & 94.6 / 82.2 & 95.3 \\
        Joint velocity & 94.0 / 87.0 & 97.3 & 95.0 / 85.3 & 96.0 \\
        \rowcolor{Gray}
        \vsas{} (\textbf{Ours}) & \textbf{99.4 / 99.5} & \textbf{98.4} & \textbf{98.8 / 99.1} & \textbf{96.6} \\
        \bottomrule
    \end{tabular}
    \end{adjustbox}
\end{table}

\section{Details of Fig.~\ref{fig:mtx}: Action Change versus Visual-State and Attention Changes}
\label{sec:suppl-mtx}
Fig.~\ref{fig:mtx} supports the observation of Sec.~\ref{sec:vsas} that the policy outputs similar actions across decisions only when both the visual state and the attention stagnate, which motivates the product form of the stagnation score in Eq.~(\ref{eq:s}).
This section details how the figure is built, from the rollouts and the action change to the plotted surface.

\vspace{-0.5em}\paragraph{Rollouts.}
Fig.~\ref{fig:mtx} uses the LIBERO-ID rollouts of \groot{} N1.7 and \pifive{} from one rollout seed, 2,000 episodes per policy (four suites, 10 tasks $\times$ 50 initial states), including both successful and failed episodes.

\vspace{-0.5em}\paragraph{Action change.}
$\Delta f_t$ and $\Delta v_t$ are those of Eqs.~(\ref{eq:df}) and~(\ref{eq:dv}) with $\alpha = 0.9$.
The action change of decision $t$ compares, step by step, the commands executed after this decision with those executed after the previous one:
\begin{equation}
    \Delta a_t = \frac{1}{E}\sum_{h=1}^{E}\big\lVert \mathbf{D}^{-1}\big(\mathbf{a}_t[h]-\mathbf{a}_{t-1}[h]\big)\big\rVert_2,
    \label{eq:suppl-da}
\end{equation}
where $\mathbf{a}_t[h]$ is the $h$-th executed command of the chunk predicted at decision $t$, restricted to the six arm dimensions (translation and rotation), $\mathbf{D}$ is the diagonal matrix of the standard deviation of each dimension over all executed commands of the policy, and $E$ is the number of executed steps (8 for \groot{} N1.7 and 5 for \pifive{}).
The gripper command is discussed at the end of this section.


\vspace{-0.5em}\paragraph{Surface.}
$\Delta f_t$ and $\Delta v_t$ are converted to percentile ranks within each policy and binned on a $20\times20$ grid.
The surface is the mean $\Delta a_t$ of each cell, smoothed by a Gaussian with a standard deviation of one cell that weights every cell by its number of decisions.
The height is min--max normalized per policy.
Before normalization, the surface spans 0.60--2.18 for \groot{} N1.7 and 0.66--1.56 for \pifive{}, and for both policies its minimum is at the node of the lowest $\Delta f_t$ and $\Delta v_t$.

\vspace{-0.5em}\paragraph{Corner cells.}
\Cref{tab:suppl-mtx} gives the unsmoothed mean $\Delta a_t$ in the four corner cells of a $5\times5$ partition of the percentile ranks.
Of all 25 cells, the one in which both changes fall in their lowest fifth has the smallest $\Delta a_t$ for both policies.
When only one change is in its lowest fifth, $\Delta a_t$ stays close to its average over all decisions (1.59--1.87 against 1.65 for \groot{} N1.7, and 1.13--1.15 against 1.18 for \pifive{}), so the action change drops only when both changes are small, as in Fig.~\ref{fig:mtx}.
The pattern holds when $\Delta a_t$ is restricted to the three translation dimensions (0.60 and 0.50 in the joint-lowest cell against 1.51 and 0.99 in the joint-highest cell, for \groot{} N1.7 and \pifive{}).
The gripper command alone does not follow this pattern: its changes concentrate at high $\Delta f_t$, likely because opening or closing the gripper itself visibly changes the scene.

\begin{table}[t]
    \centering
    \caption{\textbf{Action change in the corner cells.} Mean $\Delta a_t$ (\cref{eq:suppl-da}) in the four corner cells of the $5\times5$ partition of the percentile ranks of $\Delta f_t$ and $\Delta v_t$.}
    \label{tab:suppl-mtx}
    \footnotesize
    \setlength{\tabcolsep}{5pt}
    \begin{adjustbox}{max width=\linewidth}
     \begin{tabular}{llcc}
        \toprule
        $\Delta f_t$ & $\Delta v_t$ & \groot{} N1.7 & \pifive{} \\
        \midrule
        Lowest fifth & Lowest fifth & 0.89 & 0.80 \\
        Lowest fifth & Highest fifth & 1.87 & 1.15 \\
        Highest fifth & Lowest fifth & 1.59 & 1.13 \\
        Highest fifth & Highest fifth & 2.05 & 1.45 \\
        \midrule
        \multicolumn{2}{l}{All decisions} & 1.65 & 1.18 \\
        \bottomrule
    \end{tabular}
    \end{adjustbox}
\end{table}


\section{Baseline Implementation Details}
\label{sec:suppl-baselines}
We reproduce the baselines of Tabs.~\ref{tab:detect_libero} and~\ref{tab:detect_rc} on our policies and benchmarks, following their official code or, where none applies, their equations.
This section states exactly what is computed, so that differences in numbers can be told apart from differences in implementation.
Open choices follow the original definition or an established adaptation, and \vsas{} keeps the highest AUROC under the alternatives we report (\cref{sec:suppl-stac,sec:suppl-ace}).
We give the common protocol and action dimensions first, then each baseline (\crefrange{sec:suppl-stac}{sec:suppl-safe}) and the steering baselines (\cref{sec:suppl-steer-baselines}).

\vspace{-0.5em}\paragraph{Common protocol.}
Every monitor is computed offline from one recorded rollout per episode, so no baseline changes the rollout.
At every decision the record holds the executed action chunk, $K=32$ further chunks sampled for the same observation with independent flow-matching noise, the end-effector position, the Euler iterates of the executed sample, the policy's flow-matching loss on the executed chunk (\cref{sec:suppl-diff}), and the attention rows of \cref{sec:suppl-extract}.
$\pi_0$-FAST executes its greedy decoding and draws its $K$ further chunks from the same prefix by temperature sampling of the FAST tokens (temperature 0.5, as in SAFE's released code for this policy~\cite{gu2025safe}), dropping samples that do not decode to a full chunk; it has neither Euler iterates nor a flow-matching loss.
The chunk length $H$ is fixed by each policy and the number of executed steps $E$ is set as in \cref{sec:suppl-extract}: $H=10$, $E=5$ for \pifive{} on LIBERO and for $\pi_0$-FAST; $H=50$, $E=5$ for \pifive{} on RoboCasa365 and for SmolVLA; and $H=16$, $E=8$ for both \groot{} generations.
Chunk-overlap monitors compare steps $E..H-1$ of chunk $t-1$ with steps $0..H-E-1$ of chunk $t$, i.e.\ the full overlap of $H-E$ steps, following~\cite{agia2024unpacking,huang2026actprobe,zheng2026rewindil}.
When $H > 2E$ (\pifive{} on RoboCasa365 and SmolVLA), this overlap spans 45 steps, each predicted by up to nine earlier chunks.
Episodes are scored at the horizons of \cref{sec:suppl-bench}.
Each monitor's per-decision series is scored under the common episode-level protocol (\cref{sec:suppl-protocol}) instead of its own alarm rule.

\subsection{Action dimensions and position reconstruction}
\label{sec:suppl-dims}
\paragraph{Action dimensions.}
A LIBERO action has 7 dimensions: three end-effector translation deltas, three rotation deltas, and a gripper command.
A RoboCasa365 action adds four base-motion dimensions and a flag switching between arm and base control (12 in total).
Each monitor uses the dimensions of its original definition, so on RoboCasa365 the monitors do not all see the same ones.
STAC uses the six translation and rotation dimensions: Sentinel's distance removes the gripper command, and we also drop the base-motion and control-mode dimensions, which are not end-effector motion either.
FIPER's entropy is defined on the end-effector position and uses the three translation dimensions.
TIDE, Diff-DAgger, and Accel are defined on the full policy output and use all 7 dimensions on LIBERO and all 12 on RoboCasa365.
\vsas reads no action dimension.

\vspace{-0.5em}\paragraph{Position reconstruction.}
FIPER's entropy needs predicted end-effector positions in metres, whereas the policies output normalized translation deltas.
For a velocity-controlled policy, FIPER's released code integrates the output from the measured position, accumulating the displacement of each control step.
We apply the same rule to deltas: a chunk's translation deltas are scaled by the end-effector displacement per unit command in one control step and summed cumulatively from the position measured when the chunk was generated.
We measure this scale on our rollouts as the least-squares slope between the summed executed commands and the measured displacement over each executed window: 0.011\,m on LIBERO (0.010--0.012 on every axis for all four policies) and 0.009\,m on RoboCasa365 (0.008--0.009).
It is not the controller's command limit: robosuite's \texttt{OSC\_POSE} maps a unit command to a 0.05\,m goal offset, but the goal is reset at every 20\,Hz control step and the arm covers only about a fifth of it, so integrating with 0.05\,m would overestimate the path four- to five-fold.
The scale matters because FIPER's ranges $R_d$ combine measured positions with integrated deltas.

\subsection{STAC\texorpdfstring{~\cite{agia2024unpacking}}{}}
\label{sec:suppl-stac}
STAC scores a decision by a statistical distance between the action distributions that two consecutive chunks predict for the same future steps.
We take $x$ as the $K$ sampled chunks of decision $t$ restricted to steps $0..H-E-1$ and $y$ as those of decision $t-1$ restricted to steps $E..H-1$, each flattened over the six dimensions of \cref{sec:suppl-dims}.
The distances use Sentinel's released estimators: the biased MMD estimate with an RBF kernel and the median heuristic $\gamma = 1/(2\,\mathrm{median}\,\|x-y\|^2)$, which is Sentinel's main statistic and VLA-FAIL's setting~\cite{seligmann2026vlafail}, and plug-in KL divergences in both directions between Gaussian kernel density estimates with bandwidth $\sqrt{\lambda_{\max}}$ of the pooled covariance (their App.~A.1); forward KL takes the expectation under the current chunk's samples, as in their code.
Tabs.~\ref{tab:detect_libero} and \ref{tab:detect_rc} report the MMD, the variant later work uses as the STAC baseline~\cite{gu2025safe,rao2026geometry,romer2025failure,seligmann2026vlafail}.

\subsection{TIDE\texorpdfstring{~\cite{zheng2026rewindil}}{}}
\label{sec:suppl-tide}
Rewind-IL's TIDE (their Eq.~4) is the mean squared discrepancy, over the overlapping steps and all action dimensions, between the fresh chunk and the temporally ensembled plan, i.e.\ the average of the actions that earlier chunks predicted for each step under ACT's weights $w_i = \exp(-m\,i)$, $m = 0.01$, where $i$ counts the predicting chunks from the oldest ($i=0$).
When $H \le 2E$, each overlapping step has a single earlier prediction, so the ensembled plan is the previous chunk; this holds for \pifive{}, \groot{}, and $\pi_0$-FAST on LIBERO and for \groot{} on RoboCasa365.
For \pifive{} on RoboCasa365 and for SmolVLA, the ensemble has up to nine members.
We use the executed chunks in the policy's output units.

\subsection{Diff-DAgger\texorpdfstring{~\cite{lee2025diffdagger}}{}}
\label{sec:suppl-diff}
Diff-DAgger scores a state by the policy's own training objective on the action it has just generated, averaged over noise and timestep draws.
For flow-matching policies this is $\mathbb{E}_{\tau,\epsilon}\,\|v_\theta(x_\tau, \tau, o) - (\epsilon - a)\|^2$ with $x_\tau = \tau\epsilon + (1-\tau)a$, the loss these policies were trained with.
It is evaluated on the executed, normalized chunk over the whole horizon and the real action dimensions only, inside the forward pass that produced the action: only the action expert is re-run on the cached prefix (\pifive{}, SmolVLA), or only the DiT on the cached backbone features (\groot{}).
The released code averages $N_b = 512$ draws (32 noise draws at each training timestep); following VLA-FAIL~\cite{seligmann2026vlafail}, which finds this intractable for VLAs, we use 32 draws.
The score is undefined for $\pi_0$-FAST, which has no denoising objective.

\subsection{FIPER action-chunk entropy (ACE)\texorpdfstring{~\cite{romer2025failure}}{}}
\label{sec:suppl-ace}
FIPER's action-level score bins the $K$ sampled chunks at every predicted step on a per-dimension grid with cell width $\beta R_d$, where $R_d$ is the range of dimension $d$ on calibration rollouts, and sums the Shannon entropy of the joint histogram over the horizon.
As in the paper and code, we score Cartesian end-effector positions integrated from each sample's translation deltas (\cref{sec:suppl-dims}), take $R_d$ over all sampled positions of the successful rollouts, and build the grid with the released routine.
The factor $\beta$ sets what the entropy can resolve: cells wider than the spread of the $K$ samples hold all of them (zero entropy), and cells narrower than their spacing hold one each (constant entropy).
The released configuration uses $\beta = 0.03$, while VLA-FAIL~\cite{seligmann2026vlafail} re-tunes it per policy and simulator ($0.1$ for \pifive{} and $10^{-4}$ for X-VLA on LIBERO-Plus).
We therefore recompute the entropy from the same samples for 14 values of $\beta$ (one and three times every power of ten from $10^{-6}$ to $10^{-1}$, plus $0.2$ and $0.5$), keeping everything else fixed, and Tabs.~\ref{tab:detect_libero} and \ref{tab:detect_rc} report the best value for each policy and benchmark: $0.01$ for \pifive{}, $3\times10^{-5}$ for \groot{} N1.7, $10^{-4}$ for SmolVLA, and $0.03$ for $\pi_0$-FAST on LIBERO-ID, and $0.2$ for \pifive{} and $10^{-4}$ for \groot{} N1.5 on RoboCasa365.

\subsection{Accel: denoising acceleration\texorpdfstring{~\cite{rao2026geometry}}{}}
\label{sec:suppl-accel}
Accel is the normalized total variation of the velocity along the Euler path of the executed chunk, $\mathrm{accel}_p = p\,\sum_{t=1}^{p-1}\|v_t - v_{t-1}\| / \sum_{t=0}^{p-1}\|v_t\|$, read from the forward pass that produces the action.
We score the recorded Euler iterates with the authors' \texttt{fmaccel} package (\texttt{score\_chunks}): the path is restricted to the executed window and the real action dimensions, standardized per flattened coordinate by a scale pooled over the run, and summarized at $p = 9$ of the 10 Euler steps for \pifive{} and SmolVLA (their default, the second-to-last prefix) and over the full path, $p = 4$ of 4 steps, for \groot{}.
Accel is undefined for $\pi_0$-FAST, which has no denoising path.

\subsection{SAFE\texorpdfstring{~\cite{gu2025safe}}{}}
\label{sec:suppl-safe}
SAFE trains a small classifier on an internal policy feature from rollouts labelled successful or failed; it is the only trained baseline.
We use the released code's models, losses, and training loop.

\vspace{-0.5em}\paragraph{Feature.}
SAFE reads the last-layer hidden state before it is decoded into a velocity field or token logits.
For the flow-matching policies this is the action head's output on the action tokens before the velocity projection, at the last denoising step (1,024 dimensions for \pifive{} and \groot{}, 720 for SmolVLA).
$\pi_0$-FAST has no action head, so the feature is its language model's last-layer hidden state after the final normalization (2,048 dimensions; SAFE's choice for this policy), at the positions that predict an action token.
As in SAFE, the aggregation over action tokens is selected among the first token, the last token, and the two concatenated (for $\pi_0$-FAST, the first, the last, or the mean).

\vspace{-0.5em}\paragraph{Models and training.}
SAFE-MLP is a two-layer perceptron (256 hidden units) whose sigmoid output is accumulated over the episode and trained with SAFE's loss on that cumulative score; SAFE-LSTM is a one-layer LSTM (256 units) trained with a binary cross-entropy at every decision.
Both use the code's defaults: Adam for 1,000 full-batch epochs, inverse class-frequency weights, and an $L_2$ weight penalty.
The learning rate ($10^{-5}$, $3\cdot10^{-5}$, $10^{-4}$, $3\cdot10^{-4}$, $10^{-3}$), the penalty ($10^{-3}$, $10^{-2}$, $10^{-1}$), and the aggregation are selected on held-out episodes.

\vspace{-0.5em}\paragraph{Splits.}
SAFE reports accuracy on tasks unseen in training, and we follow this setting by cross-fitting over tasks: the 40 LIBERO tasks form five folds of eight, mixed over the four suites, and the 18 RoboCasa365 tasks three folds of six.
The episodes of a fold are scored by a classifier fitted on 25 successful and 25 failed episodes from the other folds, with hyper-parameters chosen by AUROC on another 25 successful and 25 failed episodes from the other folds, so no episode is scored by a classifier that has seen it or its task.
We repeat this five times with new draws and report the mean; the standard deviation of the AUROC is 0.2--3.5 points, except 8.6 for SAFE-LSTM with \groot{} on RoboCasa365.

\vspace{-0.5em}\paragraph{Scoring.}
The per-decision score, the MLP's sigmoid output before accumulation or the LSTM's output probability, is scored under the common protocol (\cref{sec:suppl-protocol}): the same whole-episode CUSUM, 50 calibration successes drawn from all folds, and a constant conformal threshold.
SAFE itself uses a plain cumulative sum, a time-varying conformal band, and episodes cut at the shortest episode of their task.

\subsection{Steering baselines}
\label{sec:suppl-steer-baselines}
Tab.~\ref{tab:mitigate} compares \method{} with AFIL~\cite{zheng2026afil} and TraceFlow~\cite{zhang2026traceflow}, two methods that steer \pifive{} on LIBERO; we do not re-run them and take their numbers from their papers.
AFIL collects failure trajectories from rollouts of the pretrained policy and jointly trains two action generators, one on successful and one on failed trajectories, on a shared vision--language backbone; at sampling, the prediction of the failure generator steers the action away from failure, with a strength set by the distance between the two predictions at each denoising step.
TraceFlow keeps the policy frozen and adds to the velocity of its flow-matching action expert a bounded correction toward the actions of retrieved successful rollouts and away from those of retrieved failed ones; it requires a bank of stored rollouts labeled by their outcome and a retrieval head trained offline with a contrastive objective.
Its paper reports an average of 98.30\% over the four suites with settings selected per suite and 98.00\% with one shared configuration; Tab.~\ref{tab:mitigate} lists the latter, reported only as an average.
Both methods thus require additional training and an additional module, a second action generator for AFIL and a retrieval head over a bank of outcome-labeled rollouts for TraceFlow, whereas \method{} requires neither.

\section{Benchmark Details}
\label{sec:suppl-bench}
This section details the benchmarks of Sec.~\ref{sec:exp}, grouped by the experiments they serve.
Failure detection uses LIBERO-ID and RoboCasa365, the analysis of \vsas{} under distribution shift uses graded perturbations of LIBERO-Plus, and steering uses LIBERO-ID and the Long suite of LIBERO-Plus; every LIBERO-Plus experiment keeps the LIBERO-ID calibration unchanged.

\vspace{-0.5em}\paragraph{Failure detection.}
\emph{LIBERO-ID}~\cite{liu2023libero} (Tab.~\ref{tab:detect_libero}; also Fig.~\ref{fig:mtx} and Tab.~\ref{tab:ablation}):
the four suites (Spatial, Object, Goal, and Long), each with 10 tasks $\times$ 50 initial states, giving 2,000 episodes per policy and seed (6,000 over three seeds).
For every policy, an episode ends at success or at the per-suite horizon of the openpi LIBERO harness (220, 280, 300, and 520 steps, respectively).
\emph{RoboCasa365}~\cite{nasiriany2026robocasa365} (Tab.~\ref{tab:detect_rc}): the Atomic-Seen split with 18 tasks $\times$ 50 episodes, giving 900 episodes per policy and seed (2,700 over three seeds) for \pifive{} and \groot{} N1.5.
\groot{} N1.5 executes the first 8 steps of each 16-step chunk, since the baselines that measure the disagreement between consecutive action chunks require the chunks to overlap (\cref{sec:suppl-extract}).
An episode ends at success or at the task horizon set by the benchmark.

\begin{table*}[t!]
    \centering
    \caption{\textbf{Additional failure detection metrics.}
    AUROC, TPR at a 10\% false-alarm rate, and TWA as in Tabs.~\ref{tab:detect_libero} and~\ref{tab:detect_rc}, together with TNR, balanced accuracy (bAcc), and AUPRC (\cref{eq:suppl-bacc,eq:suppl-prauc}); all in \%, higher is better.
    Mean and standard deviation over the 20 calibration draws, with the three seeds pooled; SAFE is further averaged over its five cross-fits.
    Best mean per column within each setting in bold, second best underlined; -- marks a monitor that is not applicable to the policy.}
    \label{tab:suppl-metrics}
    \footnotesize
    \setlength{\tabcolsep}{4pt}
    \renewcommand{\arraystretch}{1.05}
    \begin{adjustbox}{max width=\textwidth}
    \begin{tabular}{l*{6}{c}@{\hspace{12pt}}*{6}{c}}
        \toprule
        Method & AUROC & TPR & TWA & TNR & bAcc & AUPRC
               & AUROC & TPR & TWA & TNR & bAcc & AUPRC \\
        \midrule
        & \multicolumn{6}{c}{\textit{LIBERO-ID, \pifive}} & \multicolumn{6}{c}{\textit{LIBERO-ID, \groot N1.7}} \\
        \cmidrule(lr){2-7} \cmidrule(lr){8-13}
        \lv{STAC} & 90.2\std{0.1} & 69.7\std{8.0} & \underline{65.9}\std{1.2} & \textbf{91.3}\std{4.8} & 80.5\std{2.0} & 50.5\std{0.6}
                  & 91.5\std{0.8} & 73.9\std{11.2} & 60.1\std{1.6} & 90.3\std{4.2} & 82.1\std{3.9} & 54.1\std{1.7} \\
        \lv{Diff-DAgger} & 86.9\std{0.1} & 67.7\std{5.9} & 62.3\std{0.7} & 90.6\std{6.3} & 79.2\std{0.5} & 52.9\std{0.4}
                         & 91.3\std{0.5} & 72.5\std{10.1} & 61.6\std{1.5} & \underline{91.2}\std{3.9} & 81.9\std{3.5} & 55.4\std{1.9} \\
        \lv{ACE} & 90.8\std{0.3} & 74.0\std{6.7} & 62.9\std{1.1} & \underline{90.9}\std{4.5} & 82.5\std{1.5} & 57.9\std{0.4}
                 & 85.4\std{0.3} & 56.3\std{10.0} & 55.7\std{0.8} & \textbf{91.7}\std{3.9} & 74.0\std{3.1} & 37.9\std{0.8} \\
        \lv{SAFE-MLP} & 92.4\std{0.3} & 79.4\std{8.9} & 63.0\std{1.9} & 89.6\std{5.1} & 84.5\std{2.4} & \underline{61.9}\std{1.8}
                      & 95.0\std{0.1} & 83.3\std{10.0} & 62.8\std{2.2} & 90.5\std{4.0} & 86.9\std{3.5} & 63.1\std{0.7} \\
        \lv{SAFE-LSTM} & \underline{93.3}\std{0.3} & \underline{80.7}\std{10.1} & 63.6\std{2.3} & 89.5\std{5.3} & \underline{85.1}\std{3.1} & 57.5\std{0.8}
                       & 93.9\std{0.3} & 78.6\std{9.6} & 61.8\std{1.4} & 90.1\std{4.7} & 84.3\std{2.8} & 58.4\std{0.5} \\
        \lv{TIDE} & 89.1\std{0.9} & 71.6\std{7.8} & 64.3\std{1.6} & 89.2\std{4.4} & 80.4\std{2.0} & 36.6\std{0.9}
                  & \underline{96.5}\std{0.3} & \underline{88.1}\std{5.3} & \underline{68.2}\std{1.2} & 91.0\std{4.7} & \underline{89.5}\std{1.1} & \underline{70.2}\std{1.0} \\
        \lv{Accel} & 89.0\std{0.3} & 70.6\std{6.0} & 61.5\std{0.5} & 89.9\std{3.8} & 80.3\std{1.2} & 48.0\std{0.8}
                   & 93.5\std{0.3} & 80.6\std{7.7} & 63.1\std{1.0} & 89.1\std{4.9} & 84.9\std{1.6} & 62.8\std{0.9} \\
        \rowcolor{Gray}
        \lv{\vsas{} (\textbf{Ours})} & \textbf{99.4}\std{0.0} & \textbf{99.5}\std{0.4} & \textbf{73.5}\std{0.5} & 90.6\std{3.7} & \textbf{95.1}\std{1.7} & \textbf{86.0}\std{0.2}
                            & \textbf{98.8}\std{0.0} & \textbf{99.1}\std{1.2} & \textbf{68.9}\std{0.9} & 89.3\std{4.2} & \textbf{94.2}\std{1.7} & \textbf{81.3}\std{0.3} \\
        \lightmidrule
        & \multicolumn{6}{c}{\textit{LIBERO-ID, SmolVLA}} & \multicolumn{6}{c}{\textit{LIBERO-ID, $\pi_0$-FAST}} \\
        \cmidrule(lr){2-7} \cmidrule(lr){8-13}
        \lv{STAC} & \underline{98.8}\std{0.0} & \underline{97.9}\std{1.4} & \underline{74.9}\std{1.1} & 90.5\std{3.5} & \underline{94.2}\std{1.1} & \underline{95.8}\std{0.0}
                  & 93.8\std{0.2} & 82.3\std{5.8} & \underline{68.6}\std{1.4} & 90.3\std{5.4} & 86.3\std{1.5} & 78.9\std{0.5} \\
        \lv{Diff-DAgger} & 82.0\std{0.6} & 61.2\std{10.3} & 59.6\std{0.9} & 87.8\std{7.1} & 74.5\std{2.0} & 64.7\std{1.2}
                         & -- & -- & -- & -- & -- & -- \\
        \lv{ACE} & 91.9\std{0.4} & 83.2\std{5.9} & 62.8\std{1.1} & 87.3\std{5.7} & 85.2\std{1.3} & 81.0\std{0.5}
                 & 79.6\std{0.1} & 64.6\std{3.8} & 62.1\std{0.7} & \underline{90.8}\std{4.6} & 77.7\std{1.0} & 63.5\std{0.3} \\
        \lv{SAFE-MLP} & 95.6\std{0.2} & 89.2\std{5.6} & 67.2\std{1.6} & 90.4\std{3.9} & 89.8\std{1.7} & 89.3\std{0.2}
                      & \underline{96.4}\std{0.1} & \underline{89.5}\std{4.7} & 67.8\std{1.5} & 89.3\std{4.3} & \underline{89.4}\std{0.8} & \underline{82.2}\std{0.4} \\
        \lv{SAFE-LSTM} & 97.0\std{0.1} & 92.7\std{4.7} & 69.5\std{1.4} & \textbf{91.0}\std{3.7} & 91.8\std{1.5} & 91.7\std{0.1}
                       & 93.2\std{0.7} & 81.5\std{8.8} & 66.1\std{3.1} & 89.2\std{4.3} & 85.3\std{2.8} & 67.5\std{1.5} \\
        \lv{TIDE} & 97.6\std{0.1} & 94.6\std{3.2} & \textbf{76.0}\std{1.1} & 90.3\std{4.1} & 92.4\std{0.8} & 94.1\std{0.2}
                  & 86.5\std{0.4} & 67.4\std{7.2} & 63.3\std{1.0} & 90.2\std{6.0} & 78.8\std{1.4} & 64.7\std{0.5} \\
        \lv{Accel} & 95.6\std{0.2} & 89.9\std{2.9} & 69.7\std{0.7} & 89.7\std{3.9} & 89.8\std{0.8} & 90.5\std{0.3}
                   & -- & -- & -- & -- & -- & -- \\
        \rowcolor{Gray}
        \lv{\vsas{} (\textbf{Ours})} & \textbf{99.1}\std{0.0} & \textbf{98.4}\std{2.4} & 71.4\std{1.1} & \underline{90.6}\std{4.0} & \textbf{94.5}\std{1.5} & \textbf{96.1}\std{0.1}
                            & \textbf{99.2}\std{0.0} & \textbf{98.4}\std{2.0} & \textbf{70.9}\std{1.0} & \textbf{91.0}\std{3.9} & \textbf{94.7}\std{1.4} & \textbf{93.8}\std{0.1} \\
        \lightmidrule
        & \multicolumn{6}{c}{\textit{RoboCasa365, \pifive}} & \multicolumn{6}{c}{\textit{RoboCasa365, \groot N1.5}} \\
        \cmidrule(lr){2-7} \cmidrule(lr){8-13}
        \lv{STAC} & 49.1\std{0.1} & 24.6\std{5.7} & 50.4\std{0.6} & 88.6\std{4.4} & 56.6\std{0.8} & 64.8\std{0.1}
                  & 49.2\std{0.3} & 9.8\std{3.7} & 47.4\std{0.9} & 90.0\std{3.9} & 49.9\std{0.4} & 53.5\std{0.1} \\
        \lv{Diff-DAgger} & 56.0\std{0.5} & 16.9\std{5.7} & 48.4\std{0.3} & 89.4\std{4.0} & 53.2\std{0.9} & 64.0\std{0.1}
                         & 39.2\std{0.2} & 11.9\std{5.2} & 47.4\std{1.3} & 89.6\std{5.4} & 50.7\std{0.4} & 51.2\std{0.2} \\
        \lv{ACE} & 62.8\std{0.2} & 36.1\std{5.1} & 53.9\std{0.5} & 89.7\std{4.2} & 62.9\std{0.7} & 75.2\std{0.1}
                 & 68.4\std{0.8} & 26.9\std{9.5} & 50.2\std{0.2} & \textbf{91.1}\std{3.9} & 59.0\std{2.9} & 71.2\std{1.0} \\
        \lv{SAFE-MLP} & \underline{77.6}\std{0.7} & \underline{48.4}\std{9.3} & 53.1\std{0.9} & 89.3\std{4.7} & \underline{68.9}\std{2.5} & \underline{83.5}\std{0.5}
                      & \underline{77.0}\std{0.8} & \underline{45.3}\std{9.3} & 53.2\std{0.7} & 89.6\std{4.6} & \underline{67.5}\std{2.5} & \underline{79.3}\std{0.7} \\
        \lv{SAFE-LSTM} & 72.4\std{1.5} & 34.1\std{10.0} & 51.4\std{0.7} & 89.8\std{4.5} & 62.0\std{2.9} & 78.6\std{0.9}
                       & 70.0\std{1.6} & 34.8\std{10.8} & 50.8\std{1.0} & 87.6\std{4.6} & 61.2\std{3.4} & 71.2\std{1.1} \\
        \lv{TIDE} & 72.9\std{0.2} & 31.4\std{5.5} & \underline{54.2}\std{0.4} & \textbf{90.5}\std{3.6} & 60.9\std{1.0} & 78.5\std{0.2}
                  & 73.6\std{0.1} & 38.9\std{7.4} & \underline{55.7}\std{1.2} & 89.5\std{4.4} & 64.2\std{1.6} & 77.0\std{0.1} \\
        \lv{Accel} & 62.5\std{0.3} & 18.8\std{6.5} & 48.9\std{0.3} & 88.8\std{4.3} & 53.8\std{1.1} & 67.9\std{0.1}
                   & 70.6\std{0.2} & 35.3\std{8.6} & 54.9\std{0.7} & 87.6\std{4.9} & 61.4\std{1.9} & 74.5\std{0.1} \\
        \rowcolor{Gray}
        \lv{\vsas{} (\textbf{Ours})} & \textbf{95.5}\std{0.0} & \textbf{85.0}\std{7.6} & \textbf{60.5}\std{1.3} & \underline{89.9}\std{3.6} & \textbf{87.5}\std{2.2} & \textbf{96.4}\std{0.0}
                            & \textbf{87.4}\std{0.1} & \textbf{61.6}\std{9.7} & \textbf{56.4}\std{1.4} & \underline{90.9}\std{4.3} & \textbf{76.2}\std{2.9} & \textbf{88.6}\std{0.1} \\
        \bottomrule
    \end{tabular}
    \end{adjustbox}
\end{table*}

\vspace{-0.5em}\paragraph{\vsas{} under distribution shift.}
\emph{Graded LIBERO-Plus}~\cite{fei2025liberoplus} (Tab.~\ref{tab:shift}): three LIBERO-Plus perturbation families (camera viewpoint, robot initial state, and sensor noise), in each of which we vary a single generating parameter at three levels (\cref{sec:suppl-graded}).
Each family and level is applied to the 40 LIBERO-ID tasks with their 50 initial states and rolled out with three seeds for \pifive{} and \groot{} N1.7, giving per policy 6,000 episodes for each family and level, or 54,000 perturbed episodes in total.
Level~0 consists of the 6,000 unperturbed LIBERO-ID episodes, and the LIBERO-ID calibration is used unchanged at every level.

\vspace{-0.5em}\paragraph{Steering.}
\emph{LIBERO-ID} (Tab.~\ref{tab:mitigate}): the same four policies, tasks, initial states, and horizons as above, rolled out with and without AVS over three seeds.
\emph{LIBERO-Plus}~\cite{fei2025liberoplus} (\cref{tab:mitigate-ood}): all 2,519 Long-suite variants of its seven perturbation families, rolled out with and without AVS for \pifive{} and \groot{} N1.7 over three seeds, using the LIBERO-ID harness and horizon (520 steps) and the unchanged LIBERO-ID calibration.
We use the Long suite, the most challenging of the four suites (Tab.~\ref{tab:mitigate}).
\Cref{sec:suppl-real} describes the real-robot evaluation (Tab.~\ref{tab:real}).


\begin{table*}[t!]
    \centering
    \caption{\textbf{Failure detection with the CUSUM peak divided by the episode length.}
    Same monitors, protocol, and notation as in \cref{tab:suppl-metrics}; the TWA is not defined for this statistic.
    -- indicates that the monitor is not applicable to the policy.}
    \label{tab:suppl-metrics-len}
    \footnotesize
    \setlength{\tabcolsep}{4pt}
    \renewcommand{\arraystretch}{1.05}
    \begin{adjustbox}{max width=\textwidth}
    \begin{tabular}{l*{5}{c}@{\hspace{10pt}}*{5}{c}}
        \toprule
        Method & AUROC$~\uparrow$ & TPR$~\uparrow$ & TNR$~\uparrow$ & bAcc$~\uparrow$ & AUPRC$~\uparrow$
               & AUROC$~\uparrow$ & TPR$~\uparrow$ & TNR$~\uparrow$ & bAcc$~\uparrow$ & AUPRC$~\uparrow$ \\
        \midrule
        & \multicolumn{5}{c}{\textit{LIBERO-ID, \pifive}} & \multicolumn{5}{c}{\textit{LIBERO-ID, \groot N1.7}} \\
        \cmidrule(lr){2-6} \cmidrule(lr){7-11}
        \lv{STAC} & 68.8\std{0.5} & 44.1\std{6.7} & \underline{91.2}\std{4.4} & 67.6\std{1.7} & 29.3\std{0.2}
                  & 67.8\std{2.0} & 26.6\std{7.9} & 90.8\std{3.0} & 58.7\std{2.6} & 12.0\std{0.9} \\
        \lv{Diff-DAgger} & 71.2\std{0.0} & 49.1\std{3.6} & \textbf{91.6}\std{4.0} & 70.3\std{0.3} & 35.7\std{0.2}
                         & 74.5\std{0.1} & 38.9\std{7.5} & \textbf{91.5}\std{3.9} & 65.2\std{2.0} & 20.7\std{0.5} \\
        \lv{ACE} & 75.6\std{0.1} & 55.8\std{5.2} & 91.0\std{5.3} & 73.4\std{1.2} & \underline{43.7}\std{0.1}
                 & 36.4\std{0.7} & 4.1\std{3.0} & \underline{90.9}\std{4.2} & 47.5\std{0.8} & 4.0\std{0.4} \\
        \lv{SAFE-MLP} & 80.1\std{0.6} & 48.1\std{10.4} & 89.1\std{3.9} & 68.6\std{3.5} & 17.6\std{0.2}
                      & 82.2\std{0.4} & 48.0\std{7.9} & 89.8\std{3.8} & 68.9\std{2.2} & 28.5\std{0.9} \\
        \lv{SAFE-LSTM} & \underline{88.9}\std{0.2} & \underline{65.3}\std{12.6} & 89.4\std{5.3} & \underline{77.3}\std{4.1} & 37.4\std{1.2}
                       & 90.0\std{0.1} & 66.3\std{10.8} & 90.1\std{4.6} & 78.2\std{3.3} & 45.2\std{0.6} \\
        \lv{TIDE} & 77.7\std{0.5} & 49.3\std{8.6} & 89.3\std{4.5} & 69.3\std{2.1} & 23.0\std{0.7}
                  & \underline{91.1}\std{0.4} & \underline{74.0}\std{8.1} & 90.7\std{4.1} & \underline{82.3}\std{2.3} & \underline{53.9}\std{0.9} \\
        \lv{Accel} & 70.2\std{0.5} & 48.6\std{4.1} & 89.9\std{4.6} & 69.3\std{0.6} & 32.6\std{0.6}
                   & 78.3\std{0.4} & 54.8\std{8.2} & 89.9\std{4.5} & 72.4\std{2.1} & 39.0\std{0.9} \\
        \rowcolor{Gray}
        \lv{\vsas{} (\textbf{Ours})} & \textbf{99.3}\std{0.0} & \textbf{98.5}\std{1.4} & 90.8\std{3.7} & \textbf{94.6}\std{1.3} & \textbf{84.5}\std{0.3}
                            & \textbf{98.6}\std{0.0} & \textbf{97.6}\std{1.7} & 89.6\std{4.2} & \textbf{93.6}\std{1.6} & \textbf{84.2}\std{0.1} \\
        \lightmidrule
        & \multicolumn{5}{c}{\textit{LIBERO-ID, SmolVLA}} & \multicolumn{5}{c}{\textit{LIBERO-ID, $\pi_0$-FAST}} \\
        \cmidrule(lr){2-6} \cmidrule(lr){7-11}
        \lv{STAC} & \underline{97.2}\std{0.1} & \underline{93.2}\std{2.5} & 90.2\std{3.8} & \underline{91.7}\std{1.0} & \underline{93.2}\std{0.1}
                  & 78.5\std{0.5} & 59.1\std{5.3} & 89.5\std{3.7} & 74.3\std{1.0} & \underline{53.7}\std{0.6} \\
        \lv{Diff-DAgger} & 70.9\std{0.8} & 36.2\std{7.2} & 89.3\std{5.9} & 62.7\std{0.7} & 47.0\std{0.6}
                         & -- & -- & -- & -- & -- \\
        \lv{ACE} & 78.5\std{0.1} & 54.7\std{9.6} & 87.6\std{7.9} & 71.2\std{1.5} & 57.9\std{1.0}
                 & 65.5\std{0.0} & 48.9\std{5.4} & \textbf{91.1}\std{4.0} & 70.0\std{1.0} & 45.6\std{0.1} \\
        \lv{SAFE-MLP} & 90.8\std{0.3} & 76.6\std{5.5} & 90.3\std{3.8} & 83.4\std{1.4} & 81.9\std{0.7}
                      & 82.3\std{0.3} & 48.6\std{8.8} & 90.3\std{4.5} & 69.4\std{2.5} & 38.4\std{0.5} \\
        \lv{SAFE-LSTM} & 96.0\std{0.1} & 87.3\std{5.3} & \textbf{91.4}\std{3.9} & 89.4\std{1.5} & 90.1\std{0.1}
                       & \underline{88.3}\std{0.2} & \underline{60.4}\std{15.1} & 89.9\std{4.2} & \underline{75.2}\std{5.7} & 44.2\std{0.2} \\
        \lv{TIDE} & 96.7\std{0.0} & 91.4\std{5.6} & 89.7\std{4.9} & 90.6\std{1.0} & 92.4\std{0.2}
                  & 68.2\std{0.4} & 44.5\std{4.6} & 90.5\std{5.3} & 67.5\std{1.1} & 44.9\std{0.4} \\
        \lv{Accel} & 89.6\std{0.4} & 78.0\std{4.0} & \underline{90.8}\std{3.4} & 84.4\std{0.6} & 82.2\std{0.5}
                   & -- & -- & -- & -- & -- \\
        \rowcolor{Gray}
        \lv{\vsas{} (\textbf{Ours})} & \textbf{98.8}\std{0.0} & \textbf{96.8}\std{2.1} & 90.1\std{3.8} & \textbf{93.5}\std{1.0} & \textbf{95.5}\std{0.1}
                            & \textbf{98.1}\std{0.0} & \textbf{94.5}\std{5.6} & \underline{90.8}\std{3.9} & \textbf{92.7}\std{1.9} & \textbf{86.8}\std{0.2} \\
        \lightmidrule
        & \multicolumn{5}{c}{\textit{RoboCasa365, \pifive}} & \multicolumn{5}{c}{\textit{RoboCasa365, \groot N1.5}} \\
        \cmidrule(lr){2-6} \cmidrule(lr){7-11}
        \lv{STAC} & 38.2\std{0.1} & 15.9\std{4.1} & 89.4\std{4.2} & 52.6\std{0.4} & 57.0\std{0.1}
                  & 24.4\std{0.1} & 0.6\std{0.5} & 90.5\std{4.1} & 45.6\std{1.8} & 39.1\std{0.0} \\
        \lv{Diff-DAgger} & 47.1\std{0.8} & 10.6\std{3.6} & 89.4\std{3.9} & 50.0\std{0.3} & 56.4\std{0.3}
                         & 24.5\std{0.2} & 3.4\std{0.9} & 90.0\std{4.6} & 46.7\std{1.9} & 40.4\std{0.2} \\
        \lv{ACE} & 60.2\std{0.2} & 31.5\std{4.4} & 89.7\std{4.5} & \underline{60.6}\std{0.4} & 72.5\std{0.1}
                 & 39.4\std{1.7} & 5.7\std{2.3} & \textbf{91.1}\std{3.6} & 48.4\std{0.7} & 47.9\std{1.0} \\
        \lv{SAFE-MLP} & \underline{67.3}\std{0.6} & \underline{32.4}\std{8.1} & 88.8\std{4.9} & \underline{60.6}\std{1.7} & \underline{75.1}\std{0.3}
                      & 57.8\std{1.2} & 19.4\std{7.9} & 89.8\std{5.0} & 54.6\std{1.6} & 62.3\std{0.8} \\
        \lv{SAFE-LSTM} & 66.4\std{0.8} & 24.5\std{6.4} & \underline{89.9}\std{4.4} & 57.2\std{1.3} & 73.1\std{0.4}
                       & \underline{63.0}\std{0.8} & 20.8\std{7.5} & 88.5\std{4.6} & 54.7\std{1.7} & 64.1\std{0.4} \\
        \lv{TIDE} & 66.8\std{0.4} & 24.9\std{4.8} & \textbf{90.4}\std{3.8} & 57.6\std{0.5} & 74.1\std{0.2}
                  & 61.7\std{0.1} & \underline{30.1}\std{5.7} & 89.9\std{4.0} & \underline{60.0}\std{1.0} & \underline{69.0}\std{0.2} \\
        \lv{Accel} & 50.4\std{0.1} & 12.2\std{3.0} & 89.3\std{3.3} & 50.7\std{0.2} & 60.0\std{0.1}
                   & 51.6\std{0.3} & 23.7\std{4.8} & 88.7\std{4.4} & 56.2\std{0.3} & 63.0\std{0.3} \\
        \rowcolor{Gray}
        \lv{\vsas{} (\textbf{Ours})} & \textbf{93.4}\std{0.1} & \textbf{79.4}\std{7.1} & \underline{89.9}\std{4.5} & \textbf{84.7}\std{1.7} & \textbf{94.9}\std{0.1}
                            & \textbf{82.8}\std{0.1} & \textbf{48.4}\std{10.9} & \underline{90.8}\std{4.4} & \textbf{69.6}\std{3.3} & \textbf{84.8}\std{0.1} \\
        \bottomrule
    \end{tabular}
    \end{adjustbox}
\end{table*}

\begin{table*}[t!]
    \centering
    \caption{\textbf{Failure detection with the episode mean of the score.}
    The episode statistic is the mean of the standardized score over the episode's decisions, without accumulation.
    Same monitors, protocol, and notation as in \cref{tab:suppl-metrics}; TWA is not defined for this statistic.}
    \label{tab:suppl-metrics-mean}
    \footnotesize
    \setlength{\tabcolsep}{4pt}
    \renewcommand{\arraystretch}{1.05}
    \begin{adjustbox}{max width=\textwidth}
    \begin{tabular}{l*{5}{c}@{\hspace{12pt}}*{5}{c}}
        \toprule
        Method & AUROC & TPR & TNR & bAcc & AUPRC
               & AUROC & TPR & TNR & bAcc & AUPRC \\
        \midrule
        & \multicolumn{5}{c}{\textit{LIBERO-ID, \pifive}} & \multicolumn{5}{c}{\textit{LIBERO-ID, \groot N1.7}} \\
        \cmidrule(lr){2-6} \cmidrule(lr){7-11}
        \lv{STAC} & 72.4\std{0.0} & 46.5\std{6.1} & 90.4\std{4.0} & 68.5\std{1.2} & 29.6\std{0.1}
                  & 82.2\std{0.0} & 40.5\std{12.2} & 91.2\std{3.8} & 65.8\std{4.3} & 19.1\std{0.1} \\
        \lv{Diff-DAgger} & 68.1\std{0.0} & 47.7\std{4.5} & \underline{91.4}\std{4.2} & 69.5\std{0.5} & 33.3\std{0.1}
                         & 72.1\std{0.0} & 38.8\std{7.1} & \textbf{91.6}\std{4.0} & 65.2\std{1.5} & 21.5\std{0.2} \\
        \lv{ACE} & 74.1\std{0.0} & 52.7\std{4.4} & \textbf{91.5}\std{4.3} & 72.1\std{0.7} & \underline{42.5}\std{0.1}
                 & 57.6\std{0.1} & 7.7\std{5.0} & \underline{91.5}\std{3.2} & 49.6\std{1.0} & 5.8\std{0.2} \\
        \lv{SAFE-MLP} & 78.9\std{0.0} & 44.5\std{11.5} & 89.1\std{4.3} & 66.8\std{3.8} & 14.9\std{0.1}
                      & 80.1\std{0.0} & 38.7\std{7.9} & 90.1\std{3.5} & 64.4\std{2.4} & 22.5\std{0.1} \\
        \lv{SAFE-LSTM} & \underline{87.6}\std{0.0} & \underline{59.5}\std{12.8} & 89.5\std{5.2} & \underline{74.5}\std{4.1} & 32.6\std{0.1}
                       & 88.6\std{0.0} & 62.1\std{10.4} & 90.2\std{4.6} & 76.2\std{3.2} & 41.1\std{0.1} \\
        \lv{TIDE} & 84.2\std{0.0} & 56.7\std{10.9} & 89.5\std{4.7} & 73.1\std{3.1} & 27.1\std{0.1}
                  & \underline{93.3}\std{0.0} & \underline{79.3}\std{6.8} & 90.4\std{4.0} & \underline{84.8}\std{1.9} & \underline{57.6}\std{0.2} \\
        \lv{Accel} & 73.9\std{0.0} & 52.7\std{3.6} & 90.6\std{4.6} & 71.7\std{0.6} & 37.6\std{0.1}
                   & 78.0\std{0.0} & 58.0\std{6.2} & 89.4\std{5.3} & 73.7\std{0.7} & 42.3\std{0.2} \\
        \rowcolor{Gray}
        \lv{\vsas{} (\textbf{Ours})} & \textbf{99.3}\std{0.0} & \textbf{98.5}\std{1.1} & 90.9\std{4.0} & \textbf{94.7}\std{1.6} & \textbf{85.5}\std{0.2}
                            & \textbf{98.4}\std{0.0} & \textbf{95.7}\std{3.4} & 90.0\std{4.1} & \textbf{92.9}\std{1.0} & \textbf{82.5}\std{0.1} \\
        \lightmidrule
        & \multicolumn{5}{c}{\textit{LIBERO-ID, SmolVLA}} & \multicolumn{5}{c}{\textit{LIBERO-ID, $\pi_0$-FAST}} \\
        \cmidrule(lr){2-6} \cmidrule(lr){7-11}
        \lv{STAC} & \underline{96.7}\std{0.0} & \underline{91.1}\std{4.4} & 89.2\std{4.0} & 90.2\std{1.0} & 91.2\std{0.0}
                  & 78.1\std{0.0} & \underline{60.9}\std{4.9} & 90.4\std{4.5} & \underline{75.6}\std{0.6} & \underline{56.9}\std{0.0} \\
        \lv{Diff-DAgger} & 68.8\std{0.0} & 36.2\std{7.5} & 89.3\std{5.8} & 62.8\std{0.9} & 46.3\std{0.1}
                         & -- & -- & -- & -- & -- \\
        \lv{ACE} & 75.9\std{0.0} & 46.5\std{9.3} & 88.0\std{7.2} & 67.2\std{1.5} & 52.4\std{0.1}
                 & 65.9\std{0.0} & 47.8\std{3.8} & \underline{91.0}\std{3.9} & 69.4\std{0.4} & 45.6\std{0.1} \\
        \lv{SAFE-MLP} & 88.1\std{0.0} & 61.4\std{8.7} & \textbf{90.8}\std{4.3} & 76.1\std{2.4} & 72.1\std{0.1}
                      & 86.5\std{0.0} & 59.9\std{10.8} & 89.6\std{4.3} & 74.7\std{3.6} & 43.0\std{0.1} \\
        \lv{SAFE-LSTM} & 96.3\std{0.0} & 86.0\std{5.9} & \underline{90.7}\std{4.3} & 88.4\std{1.5} & 89.3\std{0.1}
                       & \underline{87.9}\std{0.0} & 59.5\std{14.8} & 90.0\std{4.1} & 74.8\std{5.5} & 43.6\std{0.1} \\
        \lv{TIDE} & 96.4\std{0.0} & \textbf{91.6}\std{4.6} & 89.9\std{4.7} & \textbf{90.7}\std{1.0} & \underline{92.4}\std{0.0}
                  & 73.8\std{0.0} & 46.4\std{4.8} & 90.9\std{4.6} & 68.6\std{0.6} & 47.5\std{0.0} \\
        \lv{Accel} & 90.9\std{0.0} & 80.0\std{4.5} & 90.4\std{4.8} & 85.2\std{0.7} & 83.9\std{0.0}
                   & -- & -- & -- & -- & -- \\
        \rowcolor{Gray}
        \lv{\vsas{} (\textbf{Ours})} & \textbf{97.8}\std{0.0} & 90.7\std{5.5} & 90.4\std{4.3} & \underline{90.6}\std{0.7} & \textbf{92.5}\std{0.0}
                            & \textbf{98.3}\std{0.0} & \textbf{95.0}\std{3.9} & \textbf{91.2}\std{3.4} & \textbf{93.1}\std{1.0} & \textbf{88.3}\std{0.1} \\
        \lightmidrule
        & \multicolumn{5}{c}{\textit{RoboCasa365, \pifive}} & \multicolumn{5}{c}{\textit{RoboCasa365, \groot N1.5}} \\
        \cmidrule(lr){2-6} \cmidrule(lr){7-11}
        \lv{STAC} & 39.6\std{0.2} & 15.4\std{4.5} & 88.8\std{5.2} & 52.1\std{0.5} & 57.2\std{0.2}
                  & 28.8\std{0.1} & 1.0\std{0.8} & \underline{90.6}\std{3.8} & 45.8\std{1.5} & 40.8\std{0.1} \\
        \lv{Diff-DAgger} & 45.3\std{0.1} & 12.0\std{3.9} & 89.1\std{4.1} & 50.6\std{0.3} & 56.4\std{0.1}
                         & 26.7\std{0.1} & 2.8\std{0.8} & 90.3\std{4.2} & 46.6\std{1.7} & 40.9\std{0.1} \\
        \lv{ACE} & 60.8\std{2.1} & \underline{33.7}\std{4.7} & 89.7\std{4.1} & \underline{61.7}\std{0.4} & 74.0\std{0.5}
                 & 52.5\std{0.2} & 8.9\std{4.6} & 90.4\std{3.8} & 49.6\std{0.5} & 55.1\std{0.2} \\
        \lv{SAFE-MLP} & \underline{72.6}\std{0.2} & 32.8\std{8.0} & 88.9\std{4.6} & 60.9\std{1.9} & \underline{77.5}\std{0.2}
                      & \underline{67.8}\std{0.2} & 22.9\std{9.0} & 89.6\std{4.8} & 56.3\std{2.2} & 67.8\std{0.2} \\
        \lv{SAFE-LSTM} & 70.1\std{0.2} & 26.1\std{7.9} & 89.9\std{4.4} & 58.0\std{2.1} & 75.3\std{0.2}
                       & 64.7\std{0.2} & 20.4\std{7.0} & 88.9\std{4.6} & 54.6\std{1.4} & 65.4\std{0.2} \\
        \lv{TIDE} & 63.8\std{0.2} & 25.1\std{4.9} & \textbf{90.4}\std{3.9} & 57.8\std{0.5} & 72.9\std{0.1}
                  & 61.7\std{0.1} & \underline{32.0}\std{5.6} & 89.0\std{4.5} & \underline{60.5}\std{0.7} & \underline{69.9}\std{0.1} \\
        \lv{Accel} & 48.1\std{0.2} & 12.4\std{3.5} & \underline{90.1}\std{3.1} & 51.3\std{0.3} & 59.8\std{0.1}
                   & 52.2\std{0.1} & 24.8\std{6.4} & 87.8\std{5.7} & 56.3\std{0.4} & 63.7\std{0.1} \\
        \rowcolor{Gray}
        \lv{\vsas{} (\textbf{Ours})} & \textbf{93.8}\std{0.1} & \textbf{78.8}\std{8.0} & 90.0\std{5.3} & \textbf{84.4}\std{1.8} & \textbf{95.1}\std{0.1}
                            & \textbf{82.1}\std{0.1} & \textbf{47.0}\std{11.7} & \textbf{90.8}\std{4.8} & \textbf{68.9}\std{3.5} & \textbf{84.3}\std{0.1} \\
        \bottomrule
    \end{tabular}
    \end{adjustbox}
\end{table*}

\section{Evaluation Protocol and Additional Detection Metrics}
\label{sec:suppl-eval}
This section specifies how the failure monitors are evaluated and extends the detection results of Tabs.~\ref{tab:detect_libero} and~\ref{tab:detect_rc}.
\cref{sec:suppl-protocol} details the common protocol and metrics, \cref{sec:suppl-allmetrics} reports additional metrics and two episode statistics that do not grow with the episode length, and \cref{sec:suppl-stats} gives the standard deviations of the main results.

\subsection{Evaluation Protocol and Metrics}
\label{sec:suppl-protocol}

All failure monitors, \vsas{} and the baselines alike, are evaluated under one common protocol, which we detail here: the scores and seeds, the detection protocol and metrics, and the calibration data.

\paragraph{Scores and seeds.}
Each monitor yields one score per decision, oriented by its definition so that a higher score is more failure-like.
The scores are accumulated by the one-sided CUSUM of Eq.~(\ref{eq:cusum}), $S_t = \max(0, S_{t-1} + z_t - c)$, where $z_t$ is the score standardized by the mean and standard deviation of the calibration decisions and $c = 0.25$.
Each policy is rolled out with three different random seeds.
The episodes of the three seeds are pooled per policy and benchmark (\cref{sec:suppl-bench}) for both calibration and evaluation.

\vspace{-0.5em}\paragraph{Detection and metrics.}
We follow the protocol of~\cite{rao2026geometry}.
Calibration draws $M = 50$ successful episodes at random; the draw is repeated 20 times and every metric is averaged over the draws.
The episode statistic is the peak of the CUSUM, and AUROC is computed on it over all episodes outside the calibration set.
The alarm height is the split-conformal order statistic of the calibration peaks, the $\lceil (M+1)(1-\delta) \rceil$-th smallest with $\delta = 0.1$ (the 46th of 50), which bounds the false-alarm rate on exchangeable successes by 10\%.
An episode is detected at the first decision at which its CUSUM exceeds this height, and the true-positive rate (TPR) is the fraction of failed episodes that are detected.
The timestep-wise accuracy (TWA) of FIPER~\cite{romer2025failure} is computed with their released routine as half the true-negative rate plus half the mean of $1 - \mathrm{DT}$ over failed episodes, where $\mathrm{DT}$ is the detection time as a fraction of the episode length and undetected failures contribute zero.
Tabs.~\ref{tab:detect_libero} and \ref{tab:detect_rc} report AUROC, TPR at a 10\% false-alarm rate, and TWA, and \cref{sec:suppl-allmetrics} reports additional metrics.

\vspace{-0.5em}\paragraph{Calibration data.}
Every monitor estimates its calibration quantities from the $M = 50$ successful calibration episodes of each draw: the standardization, the alarm height, and the distributions $F_{\Delta f}$ and $F_{\Delta v}$ of \vsas{}.
For steering, the amplification of Eq.~(\ref{eq:fmod}) uses $F_{\Delta f}$, $F_{\Delta v}$ fitted on 50 unsteered successes.

\subsection{Additional Detection Metrics}
\label{sec:suppl-allmetrics}
In addition to the AUROC, TPR, and TWA of Tabs.~\ref{tab:detect_libero} and~\ref{tab:detect_rc}, we report additional metrics including the true-negative rate (TNR), the balanced accuracy (bAcc), and the area under the precision--recall curve (AUPRC) of every monitor, together with the standard deviation of each metric over the 20 calibration draws, as shown in~\cref{tab:suppl-metrics}.
Let TP and FN be the numbers of failed episodes with and without an alarm, and TN and FP the numbers of successful episodes without and with an alarm, among the episodes outside the calibration set.
Then
\begin{equation}
\begin{aligned}
    \mathrm{TPR}  &= \frac{\mathrm{TP}}{\mathrm{TP}+\mathrm{FN}}, \\
    \mathrm{TNR}  &= \frac{\mathrm{TN}}{\mathrm{TN}+\mathrm{FP}}, \\
    \mathrm{bAcc} &= \frac{\mathrm{TPR}+\mathrm{TNR}}{2}.
\end{aligned}
\label{eq:suppl-bacc}
\end{equation}

AUPRC is computed on the episode statistic with failures as the positive class, as the average precision
\begin{equation}
    \mathrm{AUPRC} = \sum_{n} \left(R_n - R_{n-1}\right) P_n,
    \label{eq:suppl-prauc}
\end{equation}
where $P_n$ and $R_n$ are the precision and the recall at the $n$-th threshold on the statistic.
Unlike AUROC, AUPRC depends on the fraction of failed episodes, which is 3--19\% on LIBERO-ID and 53--57\% on RoboCasa365.

The conformal alarm height keeps the TNR of every monitor close to its 90\% target (87.3--91.7\%), so the monitors differ mainly in how many failures they detect and how early.
\vsas{} has the highest AUROC, AUPRC, TPR, and balanced accuracy in all six settings and the highest TWA in five, the exception being SmolVLA, where TIDE and STAC raise alarms earlier.
Over the calibration draws, the AUROC and AUPRC of every monitor vary by at most 1.9 points, whereas the metrics that depend on the alarm height vary more, by up to 11.2 points for the TPR, since the height is set from 50 calibration episodes.

\vspace{-0.5em}\paragraph{Normalizing by the episode length.}
The CUSUM is a cumulative sum, which we use following prior work~\cite{rao2026geometry}.
Since a failed episode runs to the horizon while a successful one ends earlier, the peak of a failed episode could be larger partly because it is longer.
To correct for this length bias, \cref{tab:suppl-metrics-len} repeats the evaluation with the peak divided by the number of decisions of the episode, keeping the calibration and the conformal height otherwise unchanged.
The length is known only when the episode ends, so this statistic gives no alarm time, and the TWA is omitted.
With this normalization, the AUROC of \vsas{} changes by at most 4.6 points, whereas that of the baselines drops by more than five points in 32 of 40 cases, and \vsas{} remains the best in AUROC, AUPRC, TPR, and balanced accuracy in all six settings.

\vspace{-0.5em}\paragraph{Episode mean without accumulation.}
As a second statistic that does not grow with the episode length, \cref{tab:suppl-metrics-mean} replaces the CUSUM peak with the mean of the standardized score over the decisions of the episode.
Like the normalized peak, it is known only when the episode ends, so the TWA is omitted.
\vsas{} again has the highest AUROC and AUPRC in all six settings, and the highest TPR and balanced accuracy in five; on SmolVLA, TIDE and STAC have a slightly higher TPR (91.6\% and 91.1\% against 90.7\%), and TIDE a slightly higher balanced accuracy (90.7\% against 90.6\%).

\subsection{Standard Deviations}
\label{sec:suppl-stats}
Flow-matching noise is keyed by seed, episode, and decision index, and all simulations use a fixed renderer configuration on NVIDIA H100 GPUs.
\Cref{tab:suppl-avs-std} repeats Tab.~\ref{tab:mitigate} with the standard deviation of the success rate over the three seeds.
The standard deviations of the detection metrics of Tabs.~\ref{tab:detect_libero} and~\ref{tab:detect_rc}, over the 20 calibration draws, are reported in \cref{tab:suppl-metrics}.

\begin{table}[t!]
    \centering
    \caption{\textbf{Seed variation of Tab.~\ref{tab:mitigate}.} Success rate (\%) on LIBERO-ID per suite, mean $\pm$ standard deviation over the three seeds.}
    \label{tab:suppl-avs-std}
    \footnotesize
    \setlength{\tabcolsep}{3pt}
    \begin{adjustbox}{width=\linewidth}
    \begin{tabular}{lccccc}
        \toprule
        Policy & Spatial & Object & Goal & Long & Avg. \\
        \midrule
        \groot N1.7 & 96.1\std{0.7} & 97.5\std{0.5} & 96.4\std{0.2} & 87.9\std{0.9} & 94.5\std{0.2} \\
        \rowcolor{Gray}
        \lv{+ \method} & \textbf{98.0}\std{1.1} & \textbf{98.5}\std{0.6} & \textbf{97.7}\std{1.3} & \textbf{92.3}\std{0.4} & \textbf{96.6}\std{0.3} \\
        \midrule
        \pifive & 98.2\std{0.7} & 98.5\std{1.0} & 97.5\std{0.5} & 92.6\std{0.0} & 96.7\std{0.1} \\
        \rowcolor{Gray}
        \lv{+ \method} & \textbf{99.3}\std{0.4} & \textbf{98.9}\std{0.6} & \textbf{99.1}\std{0.5} & \textbf{96.1}\std{0.5} & \textbf{98.4}\std{0.3} \\
        \midrule
        $\pi_0$-FAST & 96.3\std{0.5} & 97.8\std{0.2} & 93.1\std{0.8} & 75.3\std{2.8} & 90.6\std{0.8} \\
        \rowcolor{Gray}
        \lv{+ \method} & \textbf{97.6}\std{0.3} & \textbf{99.0}\std{0.0} & \textbf{93.7}\std{0.8} & \textbf{79.3}\std{0.9} & \textbf{92.4}\std{0.5} \\
        \midrule
        SmolVLA & 85.7\std{0.7} & 86.3\std{0.7} & 83.6\std{0.5} & 66.9\std{1.2} & 80.6\std{0.1} \\
        \rowcolor{Gray}
        \lv{+ \method} & \textbf{86.3}\std{1.2} & \textbf{87.5}\std{0.9} & \textbf{84.3}\std{0.3} & \textbf{70.1}\std{0.1} & \textbf{82.1}\std{0.2} \\
        \bottomrule
    \end{tabular}
    \end{adjustbox}
\end{table}

\section{Hyperparameters, Policy-Specific Settings, and Real-Robot Setup}
\label{sec:suppl-settings}
This section gives the settings that the main paper refers to here.
\Cref{sec:suppl-extract} details the policies and how $\mathbf{f}_t$ and $\mathbf{v}_t$ are read from each, \cref{sec:suppl-avs} the per-decision procedure of \method{} (\cref{alg:avs}) and its settings and hyperparameters, \cref{sec:suppl-latency} the inference cost of this procedure, \cref{sec:suppl-avs-sens,sec:suppl-calib} the sensitivity of steering and detection to these choices, and \cref{sec:suppl-real} the real-robot setup.
The detector uses the default ${\alpha = 0.9}$ on LIBERO-ID and ${\alpha = 0.95}$ on RoboCasa365 (\cref{tab:suppl-alpha}).

\subsection{Policies, Visual States, and Visual Attention}
\label{sec:suppl-extract}

This subsection details the policies used in our experiments and the policy-specific settings referred to in Sec.~\ref{sec:exp}, including how the visual state $\mathbf{f}_t$ and the action-related visual attention $\mathbf{v}_t$ of Sec.~\ref{sec:vsas} are extracted.
\Cref{tab:suppl-policies} summarizes these settings.

\begin{table*}[t]
\centering
\setlength{\tabcolsep}{5pt}
\caption{\textbf{Per-policy settings.}
Chunk / exec.: predicted and executed steps per decision.
Cameras $\times$ tokens: number of visual-state tokens per decision.
Action queries: tokens over which $\mathbf{v}_t$ is averaged.
$^\dagger$For \groot{} N1.7, $\mathbf{f}_t$ comprises the final merged tokens and three DeepStack token sets.}
\label{tab:suppl-policies}
\resizebox{0.9\textwidth}{!}{
\begin{tabular}{lcclllc}
\toprule
Policy & Chunk / exec. & Cameras $\times$ tokens & Tap point of $\mathbf{f}_t$ & Layers for $\mathbf{v}_t$ & Action queries & Denoising \\
\midrule
\multicolumn{7}{l}{\textit{LIBERO-ID: failure detection (Tab.~\ref{tab:detect_libero}) and steering (Tab.~\ref{tab:mitigate})}} \\
\pifive{}     & 10 / 5 & $2\times256$ & SigLIP output & 18 joint self-attn. & 10 & last of 10 \\
\groot{} N1.7 & 16 / 8 & $2\times64$ ($\times4$)$^\dagger$ & merger output & 8 DiT cross-attn. & 16 (of 40 slots) & last of 4 \\
SmolVLA       & 50 / 5 & $2\times64$ & connector output & 16 action expert & 50 & last of 10 \\
$\pi_0$-FAST  & 10 / 5 & $2\times256$ & SigLIP output & 18 language model & FAST-token positions & -- (greedy) \\
\midrule
\multicolumn{7}{l}{\textit{RoboCasa365: failure detection (Tab.~\ref{tab:detect_rc})}} \\
\pifive{}     & 50 / 5 & $3\times256$ & SigLIP output & 18 joint self-attn. & 50 & last of 10 \\
\groot{} N1.5 & 16 / 8 & $3\times256$ & SigLIP, pre-projector & 8 DiT cross-attn. & 16 & last of 4 \\
\bottomrule
\end{tabular}%
}
\end{table*}
\vspace{-0.5em}\paragraph{Policies and checkpoints.}
For both failure detection (Tab.~\ref{tab:detect_libero}) and steering with AVS (Tab.~\ref{tab:mitigate}) on LIBERO-ID~\cite{liu2023libero}, we use four policies that span flow-matching (\pifive~\cite{intelligence2025pi05}, \groot{} N1.7~\cite{bjorck2025gr00t}, and SmolVLA~\cite{shukor2025smolvla}) and autoregressive ($\pi_0$-FAST~\cite{pertsch2025fast}) action generation.
For \pifive{} and SmolVLA, we use the official LIBERO checkpoints released by their authors (\texttt{pi05\_libero} of openpi and \texttt{lerobot/smolvla\_libero} of LeRobot).
\pifive{} conditions only on two camera images and the instruction and does not read proprioception, and SmolVLA has a flow-matching action expert conditioned on a SmolVLM2 prefix.
We fine-tune \groot{} N1.7 and $\pi_0$-FAST on the four LIBERO suites ourselves.
\groot{} N1.7 is fine-tuned from its released base model for 20,000 steps with a batch size of 640 and an action chunk of 16 steps; its Qwen3-VL backbone is frozen, and only the self-attention layers applied to the backbone's vision--language features and the DiT action head are trained.
$\pi_0$-FAST is fine-tuned from the openpi \texttt{pi0\_fast} base model for 10,000 steps with a batch size of 32 and an action chunk of 10 steps; it has neither an action expert nor a denoising process, and its PaliGemma backbone instead emits FAST action tokens autoregressively with greedy decoding.
The experiments on LIBERO-Plus~\cite{fei2025liberoplus}, \ie, the graded perturbations of Tab.~\ref{tab:shift} and the steering results of \cref{tab:mitigate-ood}, use the same \pifive{} and \groot{} N1.7 checkpoints and the same calibration from LIBERO-ID, as do the analyses in Fig.~\ref{fig:mtx} and Tab.~\ref{tab:ablation}.
For failure detection on RoboCasa365~\cite{nasiriany2026robocasa365} (Tab.~\ref{tab:detect_rc}), we use the official \pifive{} and \groot{} N1.5 checkpoints released by the benchmark authors.
\groot{} N1.5 on RoboCasa365 and \groot{} N1.7 on LIBERO are different model generations, and their results are never pooled.
The fine-tuned real-robot \groot{} N1.7 (Tab.~\ref{tab:real}) is described in \cref{sec:suppl-real}.

\vspace{-0.5em}\paragraph{Executed steps.}
Each policy executes only the first part of its predicted chunk before the next decision (\cref{tab:suppl-policies}).
On LIBERO-ID, \pifive{} and $\pi_0$-FAST execute the first 5 of their 10 predicted steps, \groot{} N1.7 the first 8 of 16, and SmolVLA the first 5 of 50; on RoboCasa365, \pifive{} executes the first 5 of 50 and \groot{} N1.5 the first 8 of 16.
The default setting of SmolVLA executes the entire chunk, which leaves no overlap between consecutive chunks, whereas chunk-overlap baselines such as STAC~\cite{agia2024unpacking} require one.
We therefore execute the first 5 steps for SmolVLA, the same as for \pifive{} and $\pi_0$-FAST; \groot{} N1.7 executes the first 8 steps, half of its chunk, by default.
All methods share these settings, and the base success rates in the main paper are measured under them.

\vspace{-0.5em}\paragraph{Visual state.}
We take $\mathbf{f}_t$ at the output of each policy's vision encoder, at the tap point listed in \cref{tab:suppl-policies}, over all cameras, \eg, $N = 2\times256 = 512$ tokens for \pifive{} on LIBERO-ID.
For \groot{} N1.7, the Qwen3-VL backbone passes visual features to its language model not only through the final merged tokens but also through DeepStack, which taps vision blocks 5, 11, and 17, merges each output with its own merger, and adds it to the first three language-model layers.
We therefore treat these four token sets as the visual state, so that no visual pathway into the language model bypasses AVS: $\Delta f_t$ of Eq.~(\ref{eq:df}) is computed on each set and averaged, and the amplification of Eq.~(\ref{eq:fmod}) is applied to all four.
For $\pi_0$-FAST, the third image slot holds a constant padding image that carries no observation, and we leave it out of both $\mathbf{f}_t$ and $\mathbf{v}_t$.

\vspace{-0.5em}\paragraph{Visual attention.}
We read $\mathbf{v}_t$ of Eq.~(\ref{eq:v}) from the attention that the action queries pay to the image-token positions of the features processed by the language model, at the layers in \cref{tab:suppl-policies}: all 18 joint self-attention layers for \pifive{}, the 8 image cross-attention blocks of the DiT for \groot{}, and all 16 layers of the SmolVLA action expert, in which joint self-attention and cross-attention layers alternate.
For these flow-matching policies, we read the attention at the last denoising step.
$\pi_0$-FAST has no action queries of this kind; we instead read, at all 18 layers of its language model, the attention that the positions predicting FAST action tokens pay to the 512 image tokens, and average it over these positions, whose number varies across decisions.
Since decoding is greedy, $\mathbf{v}_t$ of $\pi_0$-FAST is a deterministic function of the policy input, so $\Delta v_t$ reflects changes in the input alone, without the contribution of the noise sampled at every decision in flow-matching policies (Sec.~\ref{sec:vsas}).
The attention is averaged over the action queries that are decoded into the predicted action chunk (\cref{tab:suppl-policies}).
In every case, the row averaged over layers, heads, and queries is renormalized over the visual tokens before $\Delta v_t$ is computed.

\begin{algorithm}[t]
\caption{\textbf{Amplified Visual State (\method).}
The stagnation score that gates the amplification is read from the single forward pass that produces the action.
The visual state $\mathbf{f}_t$ is taken at the policy-specific tap point of \cref{tab:suppl-policies} (\cref{sec:suppl-extract}).}
\label{alg:avs}
\small
\begin{algorithmic}[1]
\Require Frozen policy split into the vision encoder \textsc{Encode} and the remaining network \textsc{Act}; non-visual inputs $\mathbf{x}_t$ (instruction and, if used, proprioception)
\Require EMA coefficient $\alpha$, gain $k$, exponent $\gamma$ (\cref{tab:suppl-avs}); executed steps $E$ per decision (\cref{tab:suppl-policies})
\Require $F_{\Delta f}$, $F_{\Delta v}$ from $M$ successful rollouts without \method{} (\cref{sec:suppl-protocol})
\Ensure Executed action chunks
\State Run the policy at $t=0$ without amplification, read $\mathbf{f}_0$ and $\mathbf{v}_0$, and execute the first $E$ steps of $\mathbf{a}_0$
\State $\bar{\mathbf{f}}_0 \gets \mathbf{f}_0$,\ $\bar{\mathbf{v}}_0 \gets \mathbf{v}_0$,\ $s_0 \gets 0$ \Comment{no gain at $t=1$}
\For{$t = 1, 2, \dots$ until success or the horizon}
    \State $\mathbf{f}_t \gets \textsc{Encode}(\mathbf{o}_t)$ \Comment{visual state}
    \State $\mathbf{r}_t \gets \mathbf{f}_t - \bar{\mathbf{f}}_{t-1}$ \Comment{residual (Sec.~\ref{sec:ema-residual})}
    \State $\mathbf{f}'_t \gets \mathbf{f}_t + k\, s_{t-1}^{\gamma}\, \mathbf{r}_t$ \Comment{\method, Eq.~(\ref{eq:fmod})}
    \State $(\mathbf{a}_t, \mathcal{A}_t) \gets \textsc{Act}(\mathbf{f}'_t, \mathbf{x}_t)$ \Comment{single forward pass}
    \State $\mathbf{v}_t \gets$ Eq.~(\ref{eq:v}) on $\mathcal{A}_t$ \Comment{amplified pass}
    \State $\Delta f_t \gets$ Eq.~(\ref{eq:df}) with $\mathbf{f}_t$, $\bar{\mathbf{f}}_{t-1}$ \Comment{unamplified}
    \State $\Delta v_t \gets$ Eq.~(\ref{eq:dv}) with $\mathbf{v}_t$, $\bar{\mathbf{v}}_{t-1}$
    \State $s_t \gets \bigl(1-F_{\Delta f}(\Delta f_t)\bigr)\bigl(1-F_{\Delta v}(\Delta v_t)\bigr)$ \Comment{gate for $t+1$}
    \State $\bar{\mathbf{f}}_t \gets \alpha\,\bar{\mathbf{f}}_{t-1} + (1-\alpha)\,\mathbf{f}_t$ \Comment{Eq.~(\ref{eq:ewma})}
    \State $\bar{\mathbf{v}}_t \gets \alpha\,\bar{\mathbf{v}}_{t-1} + (1-\alpha)\,\mathbf{v}_t$
    \State Execute the first $E$ steps of $\mathbf{a}_t$
\EndFor
\end{algorithmic}
\end{algorithm}

\subsection{Settings of the Visual-State Amplification}
\label{sec:suppl-avs}

\paragraph{What is modified.}
Eq.~(\ref{eq:fmod}) is applied to the visual state $\mathbf{f}_t$ of \cref{sec:suppl-extract}: the SigLIP tokens that the language model consumes for \pifive{} and $\pi_0$-FAST, the merged patch tokens and the three intermediate token sets for \groot{} N1.7, and the image tokens after the pixel-shuffle connector for SmolVLA.

\vspace{-0.5em}\paragraph{Algorithm.}
\Cref{alg:avs} summarizes \method{} at each decision.
The visual state $\mathbf{f}_t$ is amplified with the stagnation score $s_{t-1}$ of the previous decision, and the rest of the policy runs once on the amplified state, returning both the action chunk and the attention $\mathbf{v}_t$.
Both changes are then measured against the EMAs of the previous decision, $\Delta f_t$ with the unamplified $\mathbf{f}_t$ and $\Delta v_t$ with this $\mathbf{v}_t$.
Only afterwards are the EMAs updated, $\bar{\mathbf{f}}_t$ again with the unamplified tokens, and the resulting score $s_t$ sets the gain at the next decision.
Since $\mathbf{v}_t$ comes from the amplified pass, an attention shift caused by the amplification lowers $s_t$ and thus the next gain (Sec.~\ref{sec:gating}).
Decision $t=0$ only initializes the EMAs and $s_0 = 0$ leaves $t=1$ unamplified, so the first two decisions of an episode are never modified, and \method{} keeps no state beyond the two EMAs and the previous score.

\vspace{-0.5em}\paragraph{Calibration.}
$F_{\Delta f}$ and $F_{\Delta v}$ are fitted with the $\alpha$ of \cref{tab:suppl-avs} on 50 unsteered LIBERO-ID successes, or 25 on the real robot (\cref{sec:suppl-real}), and reused unchanged on LIBERO-Plus (\cref{tab:mitigate-ood}).

\vspace{-0.5em}\paragraph{Hyperparameter settings.}
\Cref{tab:suppl-avs} lists the gain $k$, exponent $\gamma$, and EMA coefficient $\alpha$ behind Tab.~\ref{tab:mitigate} and \cref{tab:mitigate-ood}.

\subsection{Inference Cost}
\label{sec:suppl-latency}
\Cref{tab:suppl-latency} reports the wall-clock time per decision of \pifive{} on one H100, measured with the official inference code from the observation passed to the policy to the returned actions, as the median over 1,000 decisions of recorded LIBERO-ID episodes after a warm-up of 30 decisions.
\vsas{} reads the stagnation score from the vision-encoder tokens and the attention weights of the same forward pass and adds 1.4~ms (3\%) to the policy alone, and the element-wise amplification of \method{} adds no measurable time on top of it.
Multi-forward monitors draw $K = 32$ additional action samples at every decision; even with the vision--language prefix computed once and all samples denoised in one batch, this adds 16.7~ms (34\%).

\subsection{Steering Sensitivity}
\label{sec:suppl-avs-sens}
\Cref{tab:suppl-sens} reports the success rate of \method{} on LIBERO-ID over the gain $k \in \{0.25, 0.5, 1\}$, the exponent $\gamma \in \{1, 2, 4\}$, and the EMA coefficient $\alpha \in \{0.66, 0.8, 0.9\}$, for \pifive{} and \groot{} N1.7 with three seeds per setting.
All 27 settings improve over the base policies of Tab.~\ref{tab:mitigate} (96.7\% and 94.5\%), with success rates of 97.0--98.4\% for \pifive{} and 95.1--96.6\% for \groot{} N1.7.
The settings of Tab.~\ref{tab:mitigate}, $k = 1$ and $\gamma = 1$ with $\alpha = 0.9$ for \pifive{} and $\alpha = 0.8$ for \groot{} N1.7, are the best of the grid.
A larger gain $k$ helps more on average, and $\gamma = 4$, which concentrates the gain on the strongest stagnation, does slightly worse than $\gamma = 1$.

\subsection{Reference Sensitivity for Failure Detection}
\label{sec:suppl-calib}
\Cref{tab:suppl-alpha} reports \vsas{} with the previous decision as the reference ($\alpha = 0$) and with the EMA reference of Eq.~(\ref{eq:ewma}) at $\alpha \in \{0.66, 0.8, 0.9, 0.95\}$.
On LIBERO-ID, the default $\alpha = 0.9$ is best or tied-best in AUROC for all four policies, and every $\alpha$ from 0.8 to 0.95 stays within 0.5 points of it.
On RoboCasa365, Tab.~\ref{tab:detect_rc} uses $\alpha = 0.95$, the best for both policies; with the LIBERO-ID value $\alpha = 0.9$, \vsas{} reaches an AUROC of 94.3\% (\pifive) and 87.3\% (\groot{} N1.5) and a TPR of 78.2\% and 58.4\%, still above every baseline.
The previous-decision reference (\vsas{} w/o EMA, Tab.~\ref{tab:ablation}) lowers the AUROC by \mbox{2.0--6.1} points on LIBERO-ID and by 17.2 and 2.9 on RoboCasa365.

\begin{table}[t!]
    \centering
    \caption{\textbf{Hyperparameter settings of \method.} Gain $k$, exponent $\gamma$, and EMA coefficient $\alpha$ of Eq.~(\ref{eq:fmod}) behind Tab.~\ref{tab:mitigate} (LIBERO-ID) and \cref{tab:mitigate-ood} (LIBERO-Plus, Long).}
    \label{tab:suppl-avs}
    \footnotesize
    \setlength{\tabcolsep}{4pt}
    \begin{adjustbox}{width=0.8\linewidth}
    \begin{tabular}{llccc}
        \toprule
        Policy & Benchmark & $k$ & $\gamma$ & $\alpha$ \\
        \midrule
        \groot N1.7 & LIBERO-ID & 1 & 1 & 0.8 \\
        \pifive & LIBERO-ID & 1 & 1 & 0.9 \\
        $\pi_0$-FAST & LIBERO-ID & 0.5 & 2 & 0.8 \\
        SmolVLA & LIBERO-ID & 0.5 & 4 & 0.66 \\
        \midrule
        \groot N1.7 & LIBERO-Plus, Long & 0.5 & 2 & 0.8 \\
        \pifive & LIBERO-Plus, Long & 1 & 2 & 0.9 \\
        \bottomrule
    \end{tabular}
    \end{adjustbox}
\end{table}

\begin{table}[t!]
    \centering
    \caption{\textbf{Per-decision cost.} Wall-clock time per decision of \pifive{} (ms; median over 1,000 decisions, one H100; in parentheses, the ratio to the policy alone).}
    \label{tab:suppl-latency}
    \setlength{\tabcolsep}{5pt}
    \resizebox{\linewidth}{!}{
    \begin{tabular}{llc}
        \toprule
        Method & Additional computation & Time (ms) \\
        \midrule
        Base policy & -- & 49.3 \\
        \vsas{} (\textbf{Ours}) & read-out of $\mathbf{f}_t$, $\mathbf{v}_t$ and EMAs & 50.7 (1.03$\times$) \\
        \vsas{} + \method{} (\textbf{Ours}) & + element-wise amplification & 50.7 (1.03$\times$) \\
        Multi-forward ($K = 32$) & 32 action samples & 66.0 (1.34$\times$) \\
        \bottomrule
    \end{tabular}%
    }
\end{table}

\begin{table*}[t!]
    \centering
    \caption{\textbf{Sensitivity of \method{} to its hyperparameters.} Success rate (\%) on LIBERO-ID over the gain $k$, exponent $\gamma$, and EMA coefficient $\alpha$ of Eq.~(\ref{eq:fmod}), mean and standard deviation over three seeds. Bold: the setting of Tab.~\ref{tab:mitigate}.}
    \label{tab:suppl-sens}
    \footnotesize
    \setlength{\tabcolsep}{6pt}
    \begin{tabular}{cccccccc}
        \toprule
        & & \multicolumn{3}{c}{\pifive{}} & \multicolumn{3}{c}{\groot{} N1.7} \\
        \cmidrule(lr){3-5} \cmidrule(lr){6-8}
        $k$ & $\gamma$ & $\alpha = 0.66$ & $0.8$ & $0.9$ & $\alpha = 0.66$ & $0.8$ & $0.9$ \\
        \midrule
        0.25 & 1 & 97.2\std{0.3} & 97.5\std{0.4} & 97.3\std{0.3} & 95.5\std{0.3} & 95.5\std{0.4} & 95.3\std{0.4} \\
        0.5 & 1 & 97.5\std{0.2} & 97.7\std{0.3} & 97.5\std{0.2} & 95.8\std{0.5} & 95.9\std{0.3} & 95.8\std{0.4} \\
        1 & 1 & 97.5\std{0.5} & 97.7\std{0.5} & \textbf{98.4}\std{0.3} & 96.1\std{0.7} & \textbf{96.6}\std{0.3} & 95.8\std{0.4} \\
        \lightmidrule
        0.25 & 2 & 97.4\std{0.1} & 97.3\std{0.7} & 97.5\std{0.3} & 95.3\std{0.1} & 95.5\std{0.5} & 95.3\std{0.7} \\
        0.5 & 2 & 97.7\std{0.1} & 97.5\std{0.0} & 97.4\std{0.1} & 95.6\std{0.3} & 95.4\std{0.5} & 95.8\std{0.6} \\
        1 & 2 & 97.8\std{0.1} & 97.6\std{0.1} & 97.7\std{0.2} & 95.8\std{0.2} & 95.9\std{0.0} & 95.7\std{0.3} \\
        \lightmidrule
        0.25 & 4 & 97.2\std{0.3} & 97.4\std{0.3} & 97.0\std{0.1} & 95.2\std{0.4} & 95.3\std{0.6} & 95.1\std{0.4} \\
        0.5 & 4 & 97.3\std{0.5} & 97.4\std{0.5} & 97.1\std{0.1} & 95.5\std{0.2} & 95.4\std{0.2} & 95.4\std{0.5} \\
        1 & 4 & 97.6\std{0.2} & 97.5\std{0.2} & 97.4\std{0.3} & 95.6\std{0.3} & 95.4\std{0.2} & 95.5\std{0.6} \\
        \bottomrule
    \end{tabular}
\end{table*}

\begin{table}[t!]
    \centering
    \caption{\textbf{Reference of Eq.~(\ref{eq:ewma}).} AUROC / TPR at a 10\% false-alarm rate (\%) of \vsas{} with the previous decision as the reference ($\alpha = 0$; \vsas{} w/o EMA in Tab.~\ref{tab:ablation}) and with the EMA reference at four values of $\alpha$. Bold: the value used in Tabs.~\ref{tab:detect_libero} and~\ref{tab:detect_rc}, \ie, the default $\alpha = 0.9$ on LIBERO-ID and $\alpha = 0.95$ on RoboCasa365, the best of the four values on the evaluation episodes.}
    \label{tab:suppl-alpha}
    \footnotesize
    \setlength{\tabcolsep}{2.6pt}
    \begin{adjustbox}{width=\linewidth}
    \begin{tabular}{lccccc}
        \toprule
        & $\alpha = 0$ & 0.66 & 0.8 & 0.9 & 0.95 \\
        \midrule
        \multicolumn{6}{l}{\textit{LIBERO-ID}} \\
        \pifive & 95.9 / 89.7 & 98.5 / 94.9 & 99.1 / 97.8 & \textbf{99.4 / 99.5} & \textbf{99.4 / 99.5} \\
        \groot{} N1.7 & 96.8 / 91.1 & 98.4 / 97.1 & 98.7 / 98.1 & \textbf{98.8 / 99.1} & 98.3 / 96.9 \\
        SmolVLA & 93.0 / 79.1 & 97.9 / 94.1 & 98.9 / 97.5 & \textbf{99.1 / 98.4} & 98.9 / 97.5 \\
        $\pi_0$-FAST & 96.2 / 87.3 & 98.5 / 95.2 & 98.9 / 97.2 & \textbf{99.2 / 98.4} & \textbf{99.2 / 98.4} \\
        \midrule
        \multicolumn{6}{l}{\textit{RoboCasa365}} \\
        \pifive & 78.3 / 44.3 & 86.9 / 58.4 & 91.0 / 67.9 & 94.3 / 78.2 & \textbf{95.5 / 85.0} \\
        \groot{} N1.5 & 84.5 / 54.9 & 85.7 / 55.4 & 86.5 / 56.6 & 87.3 / 58.4 & \textbf{87.4 / 61.6} \\
        \bottomrule
    \end{tabular}
    \end{adjustbox}
\end{table}

\subsection{Real-Robot Setup}
\label{sec:suppl-real}
\paragraph{Robot and policy setup.}
We use a 6-DoF UR10e arm equipped with a Robotiq 2F-85 gripper and \groot{} N1.7 as the VLA policy.
We provide visual observations at 30\,Hz, consisting of two $224\times224$ RGB images from RealSense D455 cameras (third-person and wrist).
The policy receives absolute joint positions as proprioceptive input.
It predicts 16-step action chunks of relative end-effector pose changes and binary gripper commands, and executes the first half of each chunk at 30\,Hz.

\begin{figure*}[t!]
    \centering
    \includegraphics[width=0.9\linewidth]{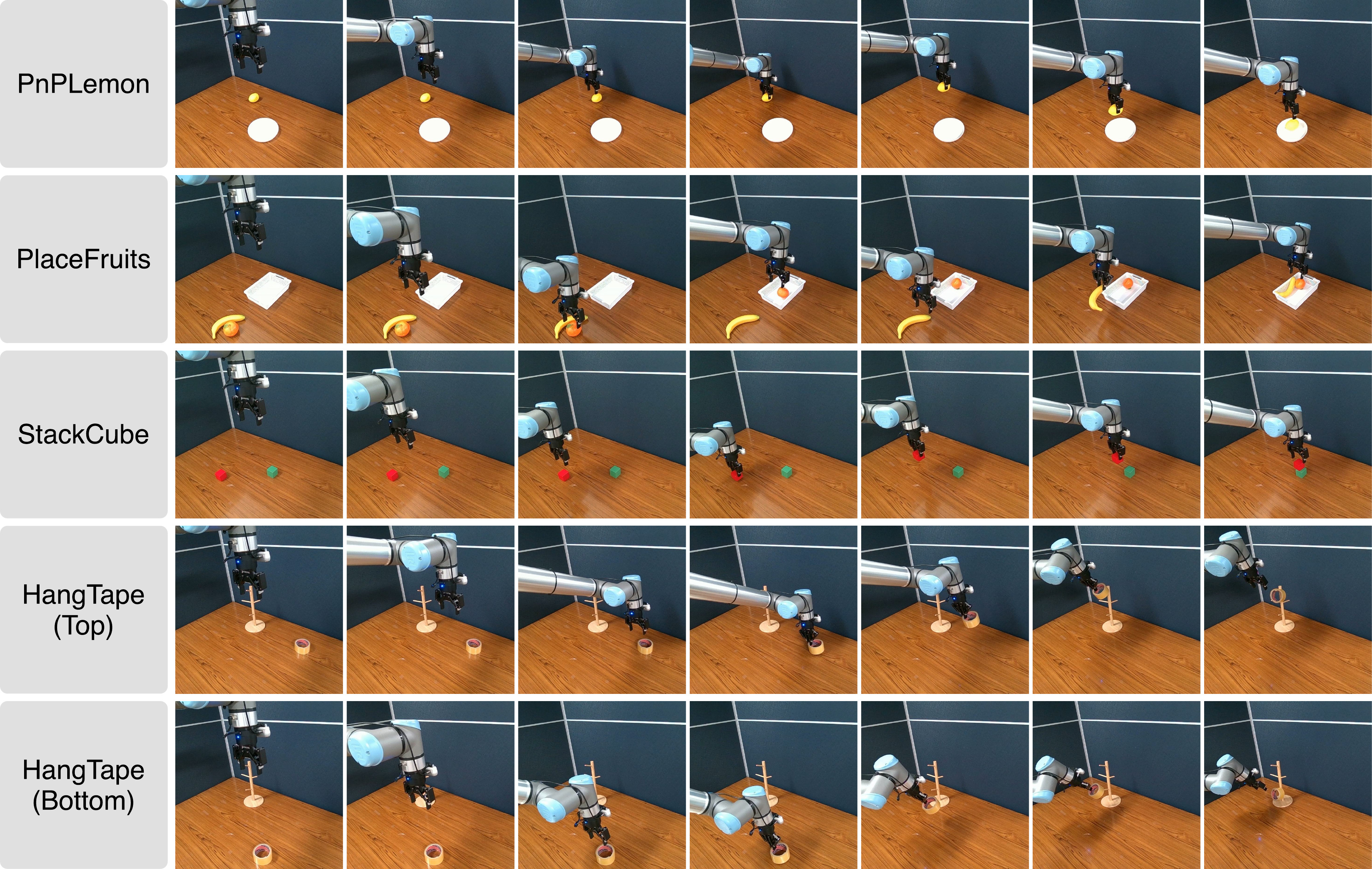}
    \caption{\textbf{Task examples from real-world experiments.}}
    \label{fig:suppl-real-tasks}
\end{figure*}

\vspace{-0.5em}\paragraph{Task details.}
We fine-tune and evaluate the policy on four tasks: PnPLemon, PlaceFruits, StackCube, and HangTape.
The task instructions are:
\begin{itemize}[leftmargin=2em]
    \item \emph{PnPLemon}: put the lemon on the plate.
    \item \emph{PlaceFruits}: put the orange and the banana in the basket.
    \item \emph{StackCube}: stack the red cube on the green cube.
    \item \emph{HangTape}: hang the tape on the \{top/bottom\} peg.
\end{itemize}
For the first three tasks, we use 12 predefined initial object configurations per task.
For HangTape, we combine six initial tape positions with two target pegs, yielding 12 configurations.
See \cref{fig:suppl-real-tasks} for task examples from the real-world experiments.

\vspace{-0.5em}\paragraph{Post-training and evaluation protocol.}
We post-train the policy for 20,000 steps on two NVIDIA H100 GPUs using a global batch size of 320 and a learning rate of $10^{-4}$, with the remaining training hyperparameters set to their defaults.
The training set contains 24 demonstrations per task across 4 tasks (96 demonstrations in total).
We evaluate the policy with and without \method over 24 rollouts per task, with two rollouts from each of 12 initial configurations.
For each task, we set the time limit to three times the duration of its longest demonstration trajectory.
For calibration, we use 25 successful rollouts collected with the base policy without \method.
Following the LIBERO setup, we set $\alpha=0.8$, $k=1.0$, and $\gamma=1.0$.
We report task success rates (\%).


\section{Per-Family Results on LIBERO-Plus Long}
\label{sec:suppl-ood}
\Cref{tab:mitigate-ood} gives the per-family success rates behind the out-of-distribution results of Sec.~\ref{sec:exp-results}, with the settings of \cref{tab:suppl-avs}.
\method improves every family for both policies, by 0.8 to 3.8 points for \pifive and by 0.3 to 2.3 points for \groot N1.7.

\begin{table*}[t!]
    \centering
    \caption{\textbf{\method under out-of-distribution.} Success rate (\%) on LIBERO-Plus~\cite{fei2025liberoplus} of the Long suite, per perturbation family (number of variants in parentheses) and over all 2,519 variants; three noise seeds. Calibration on successful LIBERO-ID episodes.}
    \label{tab:mitigate-ood}
    \footnotesize
    \setlength{\tabcolsep}{4pt}
    \renewcommand{\arraystretch}{1.1}
    \begin{adjustbox}{width=\textwidth}
    \begin{tabular}{lcccccccc}
        \toprule
        Policy & Camera~\nvar{419} & Robot init.~\nvar{393} & Language~\nvar{383} & Light~\nvar{274} & Texture~\nvar{289} & Noise~\nvar{449} & Layout~\nvar{312} & Avg.~\nvar{2,519} \\
        \midrule
        \pifive~\cite{intelligence2025pi05} & 53.8 & 74.6 & 88.8 & 92.0 & 90.1 & 78.0 & 87.0 & 79.1 \\
        \rowcolor{Gray}
        \lv{+ \method (\textbf{Ours})} & \textbf{55.8} & \textbf{75.5} & \textbf{89.8} & \textbf{92.8} & \textbf{93.9} & \textbf{80.3} & \textbf{90.1} & \textbf{81.1} \\
        \lightmidrule
        \groot N1.7~\cite{bjorck2025gr00t} & 40.7 & 50.3 & 80.9 & 88.2 & 87.1 & 66.1 & 67.6 & 66.6 \\
        \rowcolor{Gray}
        \lv{+ \method (\textbf{Ours})} & \textbf{43.0} & \textbf{51.2} & \textbf{82.2} & \textbf{90.1} & \textbf{88.4} & \textbf{66.4} & \textbf{68.9} & \textbf{68.0} \\
        \bottomrule
    \end{tabular}
    \end{adjustbox}
\end{table*}

\section{Details of Tab.~\ref{tab:shift}: Graded LIBERO-Plus Perturbations}
\label{sec:suppl-graded}
Table~\ref{tab:shift} tests whether \vsas{}, calibrated on LIBERO-ID, still separates failed from successful episodes as the distribution shift grows.
It uses the three perturbation families of LIBERO-Plus~\cite{fei2025liberoplus} whose strength is set by a single generating parameter: camera viewpoint, robot initial state, and sensor noise.
This section describes how each family is graded, how the perturbed episodes are rolled out, and how the stagnation fraction is calibrated.

\vspace{-0.5em}\paragraph{Levels.}
LIBERO-Plus perturbs the LIBERO tasks at graded levels.
For Tab.~\ref{tab:shift}, we grade each family by its generating parameter into levels 1 / 2 / 3, where level~3 is the hardest setting that we define and levels~2 and~1 relax it.
\begin{itemize}[leftmargin=2em]
    \item \emph{Camera viewpoint}: LIBERO-Plus orbits the third-person camera through the circle.
    We therefore orbit it horizontally about the scene by $15^\circ$ / $30^\circ$ / $45^\circ$, keeping its elevation and distance.
    \item \emph{Robot initial state}: the initial joint configuration is displaced by 0.1 / 0.3 / 0.5\,rad along a random direction, drawn separately for each of the 50 initial states, covering the 0.1--0.5\,rad span of LIBERO-Plus.
    As in its evaluation loop, the controller moves the arm to the displaced configuration during the settling steps and the first steps of the episode.
    \item \emph{Sensor noise}: a Gaussian blur of $\sigma = 4$ / 7 / 10\,px on the $256\times256$ third-person image, \ie, severities 4 / 7 / 10 of the ten Gaussian-blur severities in LIBERO-Plus, where the severity is $\sigma$ in pixels.
    As in LIBERO-Plus, the wrist image is left unchanged.
\end{itemize}

\vspace{-0.5em}\paragraph{Rollouts.}
Each perturbation is applied to the LIBERO-ID tasks and leaves them otherwise unchanged: the same 10 tasks and 50 initial states of each of the four suites, with the same instructions.
Every condition is rolled out with three seeds, which change only the policy's sampling noise, not the task, the initial state, or the perturbation.
Each family and level thus has 6,000 episodes per policy, or 54,000 perturbed episodes per policy, and level~0 consists of the 6,000 unperturbed LIBERO-ID episodes; Tab.~\ref{tab:shift} pools the three seeds.

\vspace{-0.5em}\paragraph{Calibration.}
$F_{\Delta f}$, $F_{\Delta v}$, and the threshold $\tau$ of the stagnation fraction are those of the successful LIBERO-ID episodes, and no perturbed episode enters them, so every level is evaluated with the calibration of the unperturbed setting.

\section{State--Attention Correlation and Its Role in Steering}
\label{sec:suppl-stateattn}
This section examines the two signals behind \vsas{} and how \method{} acts on them.
\Cref{sec:suppl-corr} quantifies the correlation between $\Delta f_t$ and $\Delta v_t$, and \cref{sec:suppl-random} tests whether the visual-state amplification of \method{} is needed to escape \vsas{}.

\subsection{Correlation between the Visual-State Changes and Attention Changes}
\label{sec:suppl-corr}
\begin{figure*}[t!]
    \centering
    \includegraphics[width=\linewidth]{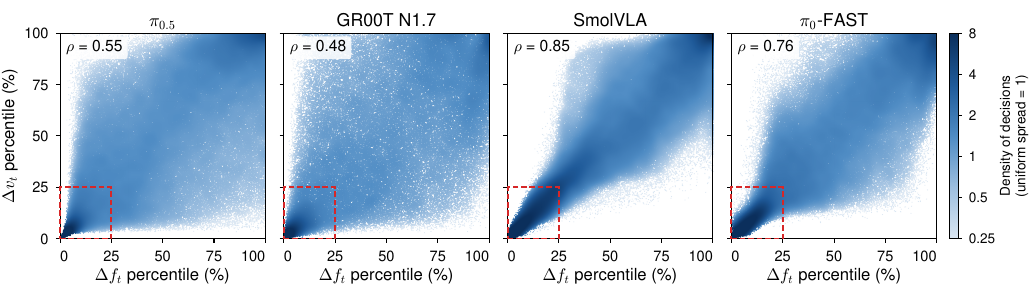}
    \caption{\textbf{Visual-state change versus attention change.} Each point is one decision of the LIBERO-ID rollouts (three seeds pooled), placed at the percentile ranks of its $\Delta f_t$ and $\Delta v_t$; $\rho$ is Spearman's correlation over all decisions. Darker points lie where decisions are denser; the scale is in multiples of the density of an even spread over the square, which is what two unrelated changes would give. The dashed box marks the decisions in which both changes are below their 25th percentile.}
    \label{fig:suppl-corr}
\end{figure*}

This subsection quantifies the correlation between $\Delta f_t$ and $\Delta v_t$ noted in Sec.~\ref{sec:exp-analysis}.
\Cref{fig:suppl-corr} plots the percentile rank of $\Delta v_t$ against that of $\Delta f_t$ for the four policies on LIBERO-ID, and \cref{tab:suppl-corr} reports Spearman's $\rho$ between the two changes over all decisions and over the decisions in which both changes are low.
Both use the rollouts of Tab.~\ref{tab:detect_libero}, which pool three rollout seeds (6,000 episodes per policy), with $\alpha = 0.9$ and without the first two decisions at which the changes are defined ($t = 1, 2$), since the EMAs are then still close to the first observation.
The two changes are positively correlated in all four policies, with $\rho$ from 0.48 for \groot{} N1.7 to 0.85 for SmolVLA.
The correlation is higher where both changes are below their 25th percentile (0.68--0.87), so the two agree most closely when both are small.
The decisions also concentrate in this region, which holds 13.7--22.3\% of all decisions, against 6.25\% if the two changes were independent.

\begin{table}[t!]
    \centering
    \caption{\textbf{Correlation between $\Delta f_t$ and $\Delta v_t$.} Spearman's $\rho$ on LIBERO-ID over all decisions and over the decisions in which both changes are below their 25th percentile (the dashed box of \cref{fig:suppl-corr}); three rollout seeds pooled.}
    \label{tab:suppl-corr}
    \footnotesize
    \setlength{\tabcolsep}{6pt}
    \begin{tabular}{lcc}
        \toprule
        Policy & All decisions & Both changes low \\
        \midrule
        \pifive{} & 0.55 & 0.77 \\
        \groot{} N1.7 & 0.48 & 0.68 \\
        SmolVLA & 0.85 & 0.87 \\
        $\pi_0$-FAST & 0.76 & 0.86 \\
        \bottomrule
    \end{tabular}
\end{table}

\subsection{Is \method{} Necessary to Escape \vsas?}
\label{sec:suppl-random}
\method{} amplifies the residual of the visual state, gated by the stagnation score.
We examine whether this particular intervention is needed: first, whether other perturbations under the same gate have the same effect, and second, whether a scripted escape motion triggered by the stagnation score can replace it.
All variants are evaluated on LIBERO-ID with \pifive{} and \groot{} N1.7, with the stagnation score and the calibration of \method{} unchanged.

\begin{table}[!b]
    \centering
    \caption{\textbf{Comparison with alternative perturbations under the same gate.} Success rate (\%) on LIBERO-ID, mean and standard deviation over three seeds.}
    \label{tab:suppl-direction}
    \footnotesize
    \setlength{\tabcolsep}{5pt}
    \begin{adjustbox}{max width=\linewidth}
    \begin{tabular}{lcc}
        \toprule
        Variant & \pifive{} & \groot{} N1.7 \\
        \midrule
        Base policy & 96.7\std{0.1} & 94.5\std{0.2} \\
        \lightmidrule
        \lv{+ Random direction} & 97.0\std{0.2} & 95.0\std{0.3} \\
        \lv{+ Vision-encoder uni-modal attn. T} & 96.3\std{0.1} & 92.2\std{0.2} \\
        \lv{+ VLA cross-modal attn. T} & 96.9\std{0.3} & 95.8\std{0.6} \\
        \lv{+ Pixel amplification} & 96.4\std{0.2} & 94.5\std{0.8} \\
        \rowcolor{Gray}
        \lv{+ \method{} (\textbf{Ours})} & \textbf{98.4}\std{0.3} & \textbf{96.6}\std{0.3} \\
        \bottomrule
    \end{tabular}
    \end{adjustbox}
\end{table}

\vspace{-0.5em}\paragraph{Alternative perturbations.}
The following four variants keep the gate of Eq.~(\ref{eq:fmod}), \ie, the stagnation score $s_{t-1}$ of the previous decision with $k = 1$ and $\gamma = 1$, and replace only what is modified.
\emph{Random direction} replaces the residual $\mathbf{r}_t$ of each visual-state token with a Gaussian random direction of the same norm, resampled at every decision.
The next two variants leave the visual state unamplified and instead adapt the attention-temperature modulation of SCALE~\cite{choi2026scale}, with the stagnation score in place of its uncertainty signal: attention logits are divided by a temperature $2^{s_{t-1}}$, which flattens the attention as stagnation grows.
\emph{Vision-encoder uni-modal attention temperature} applies this temperature to the self-attention of the vision encoder.
\emph{VLA cross-modal attention temperature} applies it to the attention that the action queries pay to the visual tokens.
\emph{Pixel amplification} applies the amplification to the input images instead of the visual state: each camera image $\mathbf{I}_t$ is replaced with $\mathbf{I}_t + s_{t-1}(\mathbf{I}_t - \bar{\mathbf{I}}_{t-1})$, clipped to the valid range, where $\bar{\mathbf{I}}_{t-1}$ is the EMA of the preceding unmodified images with the $\alpha$ of \method{}.
\Cref{tab:suppl-direction} compares them with \method{}.
For \groot{} N1.7, none of the four reaches \method{} (96.6\%): the VLA cross-modal attention temperature and the random direction stay within 1.3 points of the base policy (95.8\% and 95.0\% against 94.5\%), pixel amplification does not help (94.5\%), and the vision-encoder uni-modal attention temperature falls to 92.2\%.
For \pifive{}, all four stay within 0.5 points of the base policy (96.3--97.0\% against 96.7\%), below \method{} (98.4\%).

\begin{table}[!b]
    \centering
    \caption{\textbf{Comparison with scripted escape motions.} Success rate (\%) on LIBERO-ID when a fixed motion is triggered by the stagnation score, at the 99th, the 95th, the 90th, and the 75th percentile of the score on successful rollouts. Results from one seed (2,000 episodes per variant and policy); the rows of the base policy and \method{} are those of Tab.~\ref{tab:mitigate}.}
    \label{tab:suppl-primitive}
    \footnotesize
    \setlength{\tabcolsep}{5pt}
    \begin{adjustbox}{max width=\linewidth}
    \begin{tabular}{lcccccccc}
        \toprule
        & \multicolumn{4}{c}{\pifive{}} & \multicolumn{4}{c}{\groot{} N1.7} \\
        \cmidrule(lr){2-5} \cmidrule(lr){6-9}
        Variant & 99th & 95th & 90th & 75th & 99th & 95th & 90th & 75th \\
        \midrule
        Base policy & \multicolumn{4}{c}{96.7} & \multicolumn{4}{c}{94.5} \\
        \lightmidrule
        \lv{+ Lift} & 96.6 & 95.6 & 92.0 & 89.3 & 94.6 & 93.0 & 90.8 & 87.2 \\
        \lv{+ Backtrack} & 96.8 & 96.6 & 94.1 & 90.7 & 94.1 & 92.3 & 89.3 & 82.0 \\
        \lv{+ Random action} & 92.6 & 71.3 & 54.6 & 41.9 & 91.2 & 74.0 & 61.3 & 38.8 \\
        \rowcolor{Gray}
        \lv{+ \method{} (\textbf{Ours})} & \multicolumn{4}{c}{\textbf{98.4}} & \multicolumn{4}{c}{\textbf{96.6}} \\
        \bottomrule
    \end{tabular}
    \end{adjustbox}
\end{table}

\vspace{-0.5em}\paragraph{Scripted escape motions.}
Instead of modifying what the policy perceives, one could force the robot out of the stagnant state with a fixed motion.
We test three such motions, each triggered when the stagnation score of the previous decision exceeds a threshold, set to the 99th, the 95th, the 90th, or the 75th percentile of the score over the decisions of successful rollouts; the first two decisions of an episode never trigger.
Once triggered, the motion replaces the arm commands of the policy for up to three chunks, while the gripper keeps its last command, and the policy then resumes from a new observation.
\emph{Lift} raises the end-effector by 3\,cm with closed-loop position commands and holds it there until the next decision.
\emph{Backtrack} replays the arm commands of the last three executed chunks in reverse order with opposite signs.
\emph{Random action} draws every arm command uniformly from the input range of the controller.
After a motion, another one can be triggered only after the stagnation score has fallen below the threshold, so that motions are not repeated while the score stays high.
\Cref{tab:suppl-primitive} reports the results from one seed.
The success rate of every motion decreases as the threshold is lowered and the motion triggers more often.
Random actions are the most harmful at every threshold, lowering the success rate to 92.6\% and 91.2\% (\pifive{} and \groot{} N1.7) already at the 99th percentile and to 41.9\% and 38.8\% at the 75th.
Lift and backtrack do the least harm at the 99th percentile, where they stay within 0.4 points of the base policy (96.6\% and 96.8\% against 96.7\% for \pifive{}, 94.6\% and 94.1\% against 94.5\% for \groot{} N1.7), but fall 0.1 to 2.2 points below it at the 95th percentile and 2.6 to 12.5 points below it at the two lower thresholds.
Thus, no scripted motion improves over the base policy by more than 0.1 points at any threshold, and all remain at least 1.6 points below \method{} (98.4\% and 96.6\%).

\section{Qualitative Results}
\label{sec:suppl-qual}

\subsection{Visualization Details}
\label{sec:suppl-vis}

\paragraph{Details on Fig.~\ref{fig:quali}.}
The example is SmolVLA on the LIBERO-Goal task \emph{push the plate to the front of the stove}.
The two rows are closed-loop rollouts from the same initial state with the same random seed, one of the base policy and one with \method{} under the setting of \cref{tab:suppl-avs}.
The bottom panel plots the stagnation score $s_t$ that each rollout records at every decision, \ie, every 5 environment steps.
The curve of the base policy runs to the step limit of 300, and that of \method{} ends at step 217, where the task is completed.

\vspace{-0.5em}\paragraph{Details on Fig.~\ref{fig:avs_mech}.}
The example is \pifive{} on the LIBERO-Long task \emph{put both moka pots on the stove}.
The two rollouts share the same history up to the stagnation, so that they differ only by the amplification.
We first run the base policy alone, which stagnates and fails at the step limit of 520.
We then restore the simulator state and the two EMAs of this rollout and continue from there with \method{}, using the same flow-matching noise as the base rollout at every decision.

Both maps are drawn over the $16\times16$ visual tokens of the third-person image, upsampled to the image resolution, smoothed, and overlaid on the observation.
In the \emph{visual state} column, we compute for each token $i$ the norm of the term that Eq.~(\ref{eq:fmod}) adds to it, $k\,s_{t-1}^{\gamma}\lVert\mathbf{r}_t[i]\rVert$, and highlight the 15\% of the tokens with the largest norm, colored by this norm.
The highlight thus marks where the visual state is amplified in feature space and is not an image decoded from the amplified state; the base policy applies no amplification, so its panel shows the observation alone.
In the \emph{visual attention} column, we show the attention that the action tokens pay to the visual tokens at the last denoising step, averaged over heads and action tokens.
For clarity, we restrict the map to the third-person image and renormalize it over its tokens, and leave out background tokens that receive high attention throughout both rollouts.

\subsection{Additional Examples}
\label{sec:suppl-quali-more}
See the video on the project page for additional qualitative results on \vsas{} and \method{}.
(\url{https://hyeonbeomchoi.github.io/projects/vsas/})
For \vsas{}, the video shows successful and stagnating rollouts of all four policies next to their stagnation score $s_t$ (Eq.~(\ref{eq:s})) and its CUSUM (Eq.~(\ref{eq:cusum})).
In the successful rollouts, $s_t$ generally stays low, and the CUSUM remains below the calibrated threshold.
In the stagnating rollouts, $s_t$ stays high while the policy repeats ineffective actions, and the alarm is raised once the CUSUM crosses the threshold.
For \method{}, it compares a stagnating baseline rollout with a branch in which \method{} is switched on at a fork step, so that the two share the same history up to that step and differ only in the amplification.
With the action-related attention $\mathbf{v}_t$ overlaid on the third-person image as in Fig.~\ref{fig:avs_mech}, the baseline keeps attending to the same salient object while its $s_t$ stays close to one, whereas with \method{} the attention shifts toward the gripper and the object it moves, $s_t$ drops, and the policy escapes \vsas{}.

\end{document}